\PassOptionsToPackage{unicode}{hyperref}
\PassOptionsToPackage{hyphens}{url}
\documentclass[
  11pt,
]{article}
\usepackage{xcolor}
\usepackage[margin=2.5cm]{geometry}
\usepackage{amsmath,amssymb}
\usepackage{iftex}
\ifPDFTeX
  \usepackage[T1]{fontenc}
  \usepackage[utf8]{inputenc}
  \usepackage{textcomp} 
\else 
  \usepackage{unicode-math} 
  \defaultfontfeatures{Scale=MatchLowercase}
  \defaultfontfeatures[\rmfamily]{Ligatures=TeX,Scale=1}
\fi
\usepackage[]{mathptmx}
\ifPDFTeX\else
\fi
\IfFileExists{upquote.sty}{\usepackage{upquote}}{}
\IfFileExists{microtype.sty}{
  \usepackage[]{microtype}
  \UseMicrotypeSet[protrusion]{basicmath} 
}{}
\usepackage{setspace}
\makeatletter
\@ifundefined{KOMAClassName}{
  \IfFileExists{parskip.sty}{%
    \usepackage{parskip}
  }{
    \setlength{\parindent}{0pt}
    \setlength{\parskip}{6pt plus 2pt minus 1pt}}
}{
  \KOMAoptions{parskip=half}}
\makeatother
\usepackage{longtable,booktabs,array}
\usepackage{calc} 
\usepackage{etoolbox}
\makeatletter
\patchcmd\longtable{\par}{\if@noskipsec\mbox{}\fi\par}{}{}
\makeatother
\IfFileExists{footnotehyper.sty}{\usepackage{footnotehyper}}{\usepackage{footnote}}
\makesavenoteenv{longtable}
\usepackage{graphicx}
\makeatletter
\newsavebox\pandoc@box
\newcommand*\pandocbounded[1]{
  \sbox\pandoc@box{#1}%
  \Gscale@div\@tempa{\textheight}{\dimexpr\ht\pandoc@box+\dp\pandoc@box\relax}%
  \Gscale@div\@tempb{\linewidth}{\wd\pandoc@box}%
  \ifdim\@tempb\p@<\@tempa\p@\let\@tempa\@tempb\fi
  \ifdim\@tempa\p@<\p@\scalebox{\@tempa}{\usebox\pandoc@box}%
  \else\usebox{\pandoc@box}%
  \fi%
}
\def\fps@figure{htbp}
\makeatother
\providecommand{\tightlist}{%
  \setlength{\itemsep}{0pt}\setlength{\parskip}{0pt}}
\usepackage{bookmark}
\IfFileExists{xurl.sty}{\usepackage{xurl}}{} 
\hypersetup{
  pdftitle={Verification as a versioned component: planted controls and blind cross-family judges for AI-extracted materials data},
  pdfauthor={Tae-Eun Song1 and Manmatha Mahato2},
  hidelinks,
  pdfcreator={LaTeX via pandoc}}

\title{Verification as a versioned component: planted controls and blind
cross-family judges for AI-extracted materials data}
\author{Tae-Eun Song\textsuperscript{1} and Manmatha
Mahato\textsuperscript{2}}
\date{Manuscript · 18 December 2026}

\usepackage{newunicodechar}
\newunicodechar{−}{\ensuremath{-}}
\newunicodechar{≤}{\ensuremath{\leq}}
\newunicodechar{≥}{\ensuremath{\geq}}
\newunicodechar{×}{\ensuremath{\times}}
\newunicodechar{·}{\ensuremath{\cdot}}
\newunicodechar{±}{\ensuremath{\pm}}
\usepackage{xurl}
\begin{document}
\maketitle

\setstretch{1.3}
\textsuperscript{1} Data Analysis Laboratory, Daejeon Jungang Cheonggwa
Co., Ltd., Daejeon, Republic of Korea. \textsuperscript{2} Center for
Multidimensional Materials, Department of Physical and Macromolecular
Chemistry, Faculty of Science, Charles University, Hlavova 8, 12800
Prague 2, Czech Republic. Correspondence: higheun@gmail.com and
manmatha.mahato@natur.cuni.cz.

\section{Abstract}\label{abstract}

Language models turn papers into tables, but readers are rarely told how
often a value in such a table is wrong. We treat verification as a
component re-measured in every batch: each value carries a quotation
that code finds in the full text, two judges from different model
families read the source blind, and rows are released only when both
support them in rounds whose planted rows meet pre-committed thresholds.
The loop released 6,032 values from 1,002 MXene papers and, with new
field definitions, 20,181 for graphene, transition-metal
dichalcogenides, phosphorene, metal--organic and covalent organic
frameworks (2,089 in columns added to judged rows, checked by a unit
test and re-reading, not by the judges). Controls and outside checks
exposed errors one accuracy figure would hide: values outside the
property's definition (most of 13 errors in 200 re-read rows), recipes
attached to the wrong sample and a parsing error that passed every
in-row check. Random samples of 300 released values, read against their
sources, found every number in its source but 7.1\% (family-weighted;
95\% CI 4.2--10.2\%) attached to the wrong material, condition or
property under our pre-specified rule for combining readers, 11.3\% by
one reader alone and 12.2\% when either reader's objection counts;
MXenes had the most errors in the sample (12 of 50). In 240 re-read rows
from 73 rounds, requiring both judges gave 6.7\% wrong rows against
8.9\% for the quotation check alone (difference 2.2 points, 1.5--2.8);
its lower limit is below our preset 2-point threshold for naming a
reduction.

\section{1 Introduction}\label{introduction}

Large language models (LLMs) now read scientific papers at scale and
return tables of values. In materials science they have been used to
extract properties and synthesis conditions from
text\textsuperscript{1--3}, building on rule-based pipelines that
produced the first large text-mined databases\textsuperscript{4--7}, and
agents that search, predict and design materials now query structured
databases alongside other tools\textsuperscript{8}, including text-mined
ones (ChatMOF, for example, looks up synthesis conditions in the
text-mined DigiMOF database\textsuperscript{9,10}). Producing such a
table has become routine. Deciding how much of it to believe has not,
and in practice that decision is made row by row, by whoever happens to
use the table.

Extraction studies usually report quality for the dataset as a whole,
measured once on a labelled or judged sample: a precision and
recall\textsuperscript{11}, agreement with experts on a
subset\textsuperscript{12}, or accuracy per kind of
value\textsuperscript{13,14}, and human-labelled benchmarks give fixed
targets against which extractors can be scored\textsuperscript{15--19}.
These measures are good for comparing extractors, but they leave three
gaps. They do not tell a reader whether the row in front of them is one
of the good ones. They are seldom measured again when the prompt, the
model or the pipeline changes. And they rest on evaluation choices that
vary from paper to paper (who writes the test questions, what counts as
a correct value and whether failed runs stay in the denominator), so a
precision of 90\% in one study need not mean what it means in
another\textsuperscript{1,11}.

Our question is narrower. For each value we release, can we show the
sentence it came from, and can we test, within every batch, whether the
check that admitted it still catches errors? Several of the ingredients
exist. LLM judges have been stress-tested with planted
perturbations\textsuperscript{20}, single LLM judges show position,
verbosity and self-enhancement biases\textsuperscript{21}, and panels of
judges from different model families have been proposed to reduce the
bias of any one judge\textsuperscript{22}, planted error keys have been
argued to calibrate judges without serving as ground
truth\textsuperscript{23}, and source spans attached to extracted values
can be checked mechanically\textsuperscript{24,25}. Planted items with
known answers have long been used to test human annotators, and
pre-registration is an established way to keep analysis choices from
following the data\textsuperscript{26}. What we have not found is a
materials database in which these elements form a release gate that is
re-run in every batch, and whose released values are then sampled
against their sources so that the reader is told how often a value is
wrong. We describe this as treating verification as a versioned
component: like code and models, the checker carries a version, is
re-tested whenever it runs, and is allowed to fail.

We built such a loop and ran it first on MXenes, the two-dimensional
transition-metal carbides and nitrides introduced in
2011\textsuperscript{27,28}, whose open literature is small enough to
cover with modest resources. The open MXene resources we found are
mostly computational\textsuperscript{29,30} or focus on a single
application\textsuperscript{31}, and broader materials maps and
platforms\textsuperscript{32,33} do not link each value to its source
sentence. We then applied the same procedure, with new field
definitions, to metal--organic and covalent organic frameworks (MOFs and
COFs), graphene, MoS\textsubscript{2} and other transition-metal
dichalcogenides (TMDs) and phosphorene. Here we report what the loop
found, including where it failed. The paper makes three contributions.
First, a release protocol in which every batch tests its own checker:
quotations are confirmed in the full text by code, two judges from
different model families read the source blind, and planted rows must
meet thresholds committed before judging. Second, an audit of the
released map itself: random samples of released values read against
their sources, with the error rate reported under each rule for
combining readers (7.1--12.2\% on the current map) and the kinds of
error that remained, together with a comparison of what the same rounds
would have released with one judge or none (2.2 percentage points
between both judges and none, with an interval that crosses the
threshold we set for naming the effect). Every sampled number was found
in its source; the errors attached real numbers to the wrong material,
condition or property. Third, a record of the failures that a single
accuracy figure would have hidden, including the cases where the error
was found by a check other than the one meant to catch it, and a way to
measure an engine upgrade against the map it replaces. The resource is
the Evidence-Linked Materials Map, in which each of about 26,000 values
carries its source sentence, its measurement conditions and the round
that released it (here a map is a browsable table of released values
organized by composition and property, not an embedding plot; its MXene
part, released first, is the MXene Atlas).

\section{2 Results}\label{results}

\subsection{2.1 Every round tests its own checker before anything is
released}\label{every-round-tests-its-own-checker-before-anything-is-released}

Every round runs through the same seven steps (Fig. 1). An extractor
returns each value with its property, unit, conditions and sample name
and, for up to four samples per paper, a recipe in five steps
(precursor, etching, delamination, processing and post-treatment). Each
field must come with a quotation, and before any judging takes place,
code confirms that the quotation occurs in the full text. Two judges
from different model families, Claude and GPT (the latter through the
Codex command-line tool), then read the paper independently: they start
at the same time, each in a fresh session (an earlier controlled
experiment found that a second review catches more injected errors only
when it runs in a session separate from the one that produced the
output\textsuperscript{34}), cannot see each other's answers, are not
told which rows are planted and mark each row as supported, wrong,
missing or unclear. A row is released only when both judges support it
and its round has passed every threshold.

Rows whose answer is already known are added after the quotation check,
so that they reach the judges unfiltered and their outcome measures the
judges, not the code; they say nothing about errors that arise before
the quotation check or after judging (see the parsing error below).
Copies of rows checked against the source should be supported, and
planted errors should not be. In property rounds the planted errors
change the value, the property, the composition or the sample name, or
blank a field that the judges should report as missing; in recipe rounds
they change a number, relabel a step, borrow a quotation from another
paper or remove a material-changing operation, and from the
sample-linking rounds onwards they also attach a recipe that belongs to
another sample of the same paper. The round card (thresholds, random
seed, planted rows and answer key) is committed to version control
before the judges run (Methods; the version history confirms this order
for 119 of the 125 property rounds with a score file, and the other 6
could not be checked from version control). If either judge misses the
threshold for any kind of planted row, the round fails, none of its rows
is released and its card is left unchanged.

\subsection{2.2 Planted rows were caught, but post-release re-reads
still found definition
errors}\label{planted-rows-were-caught-but-post-release-re-reads-still-found-definition-errors}

Of the 125 property rounds with a score file, 104 passed, 9 failed, 5
were undecidable and 7 have no recorded verdict, and of 13 judged recipe
and linking rounds, 11 passed and 2 were declared invalid (Supplementary
Table 1); the median time from extraction output to score was about 1.0
h for passing rounds. Across the recent passing rounds in Table 1, the
two judges between them missed two planted rows (one each: a changed
composition missed by Claude and a changed sample name missed by GPT,
both within the round's threshold), and the share of rows supported by
both judges ranged from 87.8\% to 97.4\%. Over all 102 property rounds
that used the standard planted kinds, at least one judge caught 1,445 of
1,446 planted errors, and both judges supported 591 of 612 unchanged
copies (Fig. 2; per-round results for the first 62 rounds, up to 2
November 2026, in Supplementary Fig. 1). The largest MXene round is
described in Supplementary Note 1.

Even passing rounds released some wrong rows. After each passing round,
20 released rows were drawn at random (fixed seed, controls excluded)
and re-read against the source; this found between none and four wrong
rows per round, and across the ten MOF and COF surface-area rounds it
found 13 of 200 (6.5\%; Wilson 95\% interval 3.8--10.8\%). The 13 rows
were removed, but rows not re-read probably contain errors at a similar
rate, so wrong values remain in the released MOF and COF surface-area
data (Supplementary Note 2). Most were definition errors that both
judges had accepted, such as a value reported only as ``surface area''
being counted as a BET value or a micropore volume entered as the total
pore volume, which is the same pattern that appeared against human
labels (below). The re-reading is done by the pipeline agent (the AI
coding agent that runs the pipeline, a Claude model and therefore of the
same family as one judge), not by a person, so it is neither independent
nor a human check, and finding no errors in 20 rows remains compatible
with an error rate of about 15\%\textsuperscript{35}. Small planted sets
bound a judge's miss rate only loosely (Supplementary Note 2). The
planted rows therefore show that a judge catches a known kind of error
in a given round; they do not say how many unknown errors remain. Two
judges also help only when they fail for different reasons. In a test of
planted rows that differed only in a measurement condition, both judges
missed the same rows; this test and the rows flagged by only one judge
are analysed in Supplementary Note 2.

These checks document errors flagged in the sampled rows; the error rate
of the released map is estimated in a later section. For a first
estimate of recall, two independent model readers listed the
specific-capacitance values in 40 MXene papers drawn at random with a
fixed seed: the map contained 233 of the 265 MXene-sample values that
both readers found (87.9\%), and none of the 37 values that both readers
assigned to comparison samples without MXene. Values that both readers
missed are not counted, so this estimate is biased upwards.

\subsection{2.3 The same loop transferred to five other families with
new field
definitions}\label{the-same-loop-transferred-to-five-other-families-with-new-field-definitions}

The MXene map holds 6,032 values from 1,002 papers. With new field
definitions and the same procedure, the loop produced 20,181 values in
five other families, with 8 to 19 properties per family (Supplementary
Table 2). On the public map every released value stays linked to its
material, its property, its measurement conditions and the sentence it
was taken from, and through its property to the values of the same
property in the other families (Fig. 3). Placed on the periodic table,
most MXene values sit on titanium compositions, and cells such as Zr and
Hf hold no released value yet (Fig. 4). Of the values in the five other
families, 2,089 are areal-capacitance and retention values read from
rows that both judges had supported for gravimetric capacitance (battery
retention: battery capacity); the judges checked the row's sentence and
sample, but not these new columns, which were checked by a unit test and
a re-read instead. These maps are not meant to cover their literatures
(graphene capacitance, for example, draws on 478 papers, a small
fraction of what has been published); their purpose is to test whether
the loop still works when the field definitions change and everything
else stays fixed. Composition balance and a 20-question test of recipe
coverage are in Supplementary Note 1.

The loop also ran outside materials: on 300 open-access drug-carrier
papers the round passed the same thresholds (2,727 of 2,947 rows,
92.5\%), and for the 13 papers we could obtain, the engine released a
value within 2\% from the same paper for 123 of 124 encapsulation
efficiencies in a human-curated table\textsuperscript{36}, without
pairing formulations (Supplementary Note 3).

The maps also show where comparison is not yet possible. For specific
capacitance we built a table of pure and composite electrodes in acidic,
alkaline and neutral electrolytes, using three-electrode values
normalised to active-material mass and a pre-registered minimum of ten
papers on each side before naming a difference (Fig. 5). Of the 30
family-pair comparisons with data on both sides, five met that minimum,
and the rule allowed one difference to be stated: among pure electrodes
in alkaline electrolyte, the median for MOFs was 2.8 times that for
graphene (28 and 18 papers; medians of per-paper medians, so each paper
counts once). We did not estimate an interval for this ratio, and the
comparison is not adjusted for mass loading. In the other pairs the main
and supporting estimates pointed in different directions or the papers
were too few, and those cells are reported as undecided instead of being
filled with values measured under other conditions.

\subsection{2.4 Seven failures were caught by a check other than the one
meant to catch
them}\label{seven-failures-were-caught-by-a-check-other-than-the-one-meant-to-catch-them}

Seven failures changed the procedure (four are described here and shown
in Supplementary Fig. 2, three in Supplementary Note 4), and in each
case the error was found by a check other than the one that should have
caught it.

\emph{Controls that were wrong.} Two early recipe rounds were declared
invalid, and the judges were not the reason. In both, the judges agreed
with each other, gave reasons that matched the source and ``missed'' our
own planted rows. In the first, the answer key for intact copies had
been written under an earlier recipe rule and was not re-read when the
rule changed; in the second, a script had built ``missing step''
controls by deleting washing or measurement steps, so those controls
were in fact correct rows. When controls are less accurate than the
judges, the test measures the controls, and since then every control
whose answer depends on reading is checked against the source before
use. The same problem recurred later. One planted composition change
named the same material with only a termination suffix added, so the
judge that accepted it was right. That round had also failed the
judge-validity threshold for a reason this defect does not explain, and
we closed it instead of repairing the control and judging the same rows
again. The generator was corrected for later rounds; of the 70 earlier
rounds we could check, no other was affected.

\emph{Agreement that ignored a human definition.} On PV600, a set of
perovskite band gaps annotated by people\textsuperscript{37}, our
extraction recovered 97.4\% of labelled values (221 of 227) and 83.1\%
of its output matched a label (221 of 266), yet the judges supported 42
of the 45 extracted values that the annotators had chosen not to
include. The judges answer whether a sentence states a value; whether
that value belongs in someone else's table is a different question. The
boundary of each field is now written into the round card (``this is not
that value''), and cases on which the judges disagree go to specialists.

\emph{The wrong sample.} A value and a recipe step can each match the
text and still belong to different samples. Our first map attached one
recipe per paper to every value in that paper, and an audit found that
1,767 of 3,962 recipe-linked values carried a different sample name; in
26 of 30 pairs drawn at random the samples were indeed different.
Neither the judges nor the planted rows could detect this, because each
row was checked on its own. Once linking became a judged step with its
own planted controls, the number of values that the map displayed with
another sample's recipe (a narrower count than the 1,767 name
mismatches) fell from 913 to 103 over four passing rounds, and the
remainder are now hidden.

\emph{A number that passed every check.} A conductivity printed as 2.4 ×
10\textsuperscript{4} S cm\textsuperscript{−1} reached our text as ``2.4
× 10 4'' because the superscript had been flattened. The quotation
check, both judges and the post-round re-read compared the same string
with the same text and found them identical; the error arose later, when
the map builder converted the string to a number and dropped the
exponent. It came to light when we compared the map with values that
review articles quote from the same original papers. Fixing the parser
changed five values and no others. The error audit later found a second
parser error of the same kind, the mass unit ``mg'' read as the element
Mg, which had also passed every check that compares a row with its own
source. A comparison with 63 value claims in review articles is in
Supplementary Note 4. Checks that compare a row with its own source
cannot see an error that the row and the source share, whereas an
outside reference can.

Three further failures (text garbled by a broken font encoding,
instructions copied from another material and an error in the source
paper itself) are described in Supplementary Note 4.

\subsection{2.5 An engine upgrade was measured with a pairing rule fixed
in
advance}\label{an-engine-upgrade-was-measured-with-a-pairing-rule-fixed-in-advance}

After an engine change, old and new values describe the same papers with
different fields. Saying how far the old map can be trusted requires
pairing old rows with new ones, and the pairing rule has to be fixed
before values are compared, otherwise agreement can be manufactured
after the fact. We registered three pairing rules in turn, each
committed before its run but each registered only after the previous one
had failed, so the sequence itself was adaptive (Supplementary Fig. 3).
The first two paired rows by sample name and conditions (the second also
by electrolyte and cell type) and both left more ambiguous rows than
pairs, because the old rows lacked the condition fields that would
separate candidates; we report both as undecidable.

The third rule paired rows taken from the same source sentence (sharing
a run of 40 characters of normalised text) and used sample names to
break ties, and it was the first to meet the registered criteria. Of 340
old capacitance rows, 177 were paired (52\%; each old row with one new
row), 156 remained ambiguous and 7 had no new counterpart; within the
pairs, 170 of 177 (96.0\%) agreed in value (identical or within 1\%).
The seven differing pairs and the effect of shared new rows are
described in Supplementary Note 5. Agreement here therefore means the
same number from the same sentence, not a reproduction of the same
measurement context, and over all 340 old rows the agreeing pairs
account for 170 (50\%); because the confirmed pairs cover only about
half of the old rows, both versions remain on the map.

\subsection{2.6 Specialists answer conventions, not
values}\label{specialists-answer-conventions-not-values}

Some cases cannot be settled by a second reading, because the answer is
a convention. Such cases go to specialists as short rule questions, and
specialists are not asked to check values. In the most recent set, one
specialist (one of the authors, M.M., so these answers are not external
validation) answered six questions on capacitance (answers in
Supplementary Note 6); the last pointed to mass loading as what a
reviewer would check first. Each answer becomes a rule for later rounds.
In an earlier set the specialist settled rules on which the two judges
had split, and following either judge alone would have fixed at least
one of them wrongly (Supplementary Note 6). That answer points to the
largest gap in the maps: mass loading is rarely stated in the sentence
that reports a capacitance, so we now extract it from the methods text
as a separate field, read by both judges over the whole paper; so far
this gives a loading for 473 of 1,371 MXene gravimetric capacitance
values (34.5\%), not yet enough to match cross-family comparisons on it.

\subsection{2.7 How often is a value on the public map
wrong?}\label{how-often-is-a-value-on-the-public-map-wrong}

The planted rows and post-release re-reads above measure the checker
round by round; they do not say how often a value that a reader picks
from the public map disagrees with its source. We measured that
directly, twice, on the public map as served on 13 December 2026 (after
the manuscript snapshot; the map had 5,998--6,002 MXene values and
20,607--20,619 values in the five other families at the two
measurements). Each measurement drew 50 values at random from each of
the six families across all views of the map, including values shown
only outside the default view (300 values; fixed seeds 20261213 and
20261214). Each design, including what counts as wrong, the rule for
combining readers and the names attached to rates, was committed to
version control before any value of that measurement was read; the
second design changed one rule after the first measurement (below). A
value was counted as wrong if it was absent from the source, belonged to
another sample, property or condition, carried a changed unit, or fell
outside the property's definition. Reading went in stages. GPT (model
string gpt-6.2-sol, through the Codex command-line tool) read every
sampled value against the full text. Claude agents that did not see the
GPT verdicts re-read the rows GPT flagged and a random ten of the rows
it accepted in each family. Where the two disagreed, the pipeline agent
(the Claude model that runs the pipeline, and therefore not blind and
not independent of the map) re-read the source and decided; in the
second measurement, a fresh Claude agent that saw neither verdict then
re-read every row the pipeline agent had decided in our favour
(Methods). No specialist checked these verdicts.

The first measurement estimated that 16.8\% of values were wrong
(weighted by family size; bootstrap 95\% interval 11.7--22.2\%). The
errors had a shape. All 21 wrong MXene values reported a composite or a
modified sample under the MXene name, and all lay outside the default
view of the map, which shows only unmodified MXenes; in graphene and
phosphorene, a parser had read the mass unit ``mg'' as the element Mg,
so that lithium cells were labelled as magnesium cells (11 of the 14
sampled ``Mg'' values). No sampled value was absent from its source:
every error attached a real number to the wrong sample, condition or
property. We fixed the parser and two classification rules, marked
composite MXene values on the map, and measured again with a new,
independent sample.

The second measurement estimated 7.1\% (4.2--10.2\%) under the reader
rule fixed in its design. Rates differed by family: 12 of 50 MXene
values were wrong (24\%; Clopper--Pearson 13.1--38.2\%), 4 of 50 for
phosphorene, 4 of 49 for MOFs (one MOF value could not be judged because
its conditions appear only in the supplementary file; counting it as
right or wrong moves the MOF rate between 8.0\% and 10.0\%), 1 of 50 for
TMDs and none of 50 for graphene or COFs (0--7.1\% each). A bound that
takes the upper 95\% limit of every family at once, weighted by family
size, is 16.7\%; it is not an interval for the map-wide rate. Again no
sampled value was absent from its source. The remaining MXene errors
were mostly composite partners that the map labelled too broadly or not
at all and modified samples shown only by a code name.

Two cautions apply. First, the two measurements differ in population
(the map before and after the fixes), in sample and in one judging rule
(how a composite MXene value is judged once the map shows its partner
material, set after the first measurement and before the second was
read), so the fall from 16.8\% to 7.1\% should not be read as the effect
of the fixes. Second, the estimate depends on who judges. In the second
measurement the pipeline agent, deciding the 27 rows on which GPT and
the blind Claude re-read disagreed, reversed 19 GPT ``wrong'' verdicts
and 2 ``right'' verdicts, a shift in our favour; the fresh blind Claude
reader agreed with 16 of the 19 reversals, and the other 3 are counted
as wrong in the main figure. GPT's verdicts alone give 11.3\%
(8.0--14.8\%), and counting a value as wrong when either reader did
gives 12.2\% (8.9--15.8\%). Because most GPT-accepted rows had no second
reader, even the either-reader figure can miss errors. We report 7.1\%
as the main figure because that rule was fixed before the results, but
the range supported by these data is about 7--12\%, and we state it that
way in the abstract. These rates are not comparable with the 6.5\% found
in the MOF and COF surface-area re-reads, which sampled released rows of
particular rounds and used a different definition of error.

We also asked how much the judges themselves contribute. We returned to
the real rows extracted in 73 passing property rounds (35,788 rows from
five families and three MXene rounds; most of the 31 excluded rounds,
chiefly early MXene rounds, had no stored answer key) and compared four
release rules on the same rows: the quotation check alone, the Claude
judge alone, the GPT judge alone, and both judges, the rule we use. All
four rules apply after the quotation check, whose own effect is not
measured here. Sixty rows were drawn at random from each of the four
groups defined by the two judges' verdicts, and two readers, GPT and
fresh Claude agents, each read all 240 rows against the source without
seeing the judges' verdicts or the group. Counting a row as wrong when
either reader marked it wrong, the rule fixed as the main figure in the
design, both judges together released rows with an estimated error rate
of 6.7\% (bootstrap 95\% interval 1.7--13.3\%; conservative bound
14.6\%), against 8.9\% (3.9--15.2\%; 20.2\%) for the quotation check
alone; the paired difference was 2.2 percentage points (1.5--2.8). Rows
that only one judge supported were wrong far more often (28\% when only
Claude supported them, 40\% when only GPT did) than rows both supported
(6.7\%), but they are only 5.5\% of the extracted rows, so the Claude
judge alone would have added 0.6 points (0.2--0.9) and the GPT judge
alone 1.0 point (0.6--1.4). The difference between both judges and none
excludes zero, but the threshold fixed before reading for calling it a
reduction was a lower limit of at least 2 points, and the interval
crosses it, so we report the number without naming the effect. The
readers disagreed on 53 of the 240 rows, and on 45 of them GPT marked
the row wrong while Claude marked it right, in every group, including
rows the Claude judge had rejected. With GPT's reading alone the
difference between both judges and none is 1.9 points; with Claude's
reading alone it is 1.1 points, and the both-judge rate is 0 of 60
(conservative bound 4.9\%). Read by the other family's reader, the extra
rows a single judge would release add 0.5 points (Claude judge, GPT
reader) and 0.6 points (GPT judge, Claude reader); whether each reader
favours its own family's judge could not be determined. The level of
both the rates and the gaps therefore depends on the reader, as the
error rate of the public map did. This comparison does not test the
planted controls or the round thresholds, and no human read these rows.

\section{3 Discussion}\label{discussion}

The loop does not make extraction more accurate, and it was not designed
to. What it does is make the checking step measurable every time it
runs, with controls that can fail, and this changes what a released row
means: each row on our maps comes with the sentence it came from, the
round it passed, the planted rows that round caught and the thresholds
fixed before judging, all of which a reader can inspect.

Three observations seem to us to carry over to other settings. First,
two judges help only when they fail for different reasons, as the
condition test showed (Supplementary Note 2); this is consistent with an
earlier controlled experiment in which reviewers from different model
families found partly different planted errors (Jaccard overlap
41.2\%)\textsuperscript{38}. Second, the errors with the largest
consequences were structural (a recipe attached to the wrong sample and
a number broken after judging), and neither can be seen by a check that
looks at one row and its quotation; both were found by references
outside the row. Third, an engine upgrade is itself a measurement, and
without a pairing rule fixed in advance any agreement between old and
new values can be produced after the fact.

The approach has limits that a reader should weigh (the status of each
main claim is listed in Supplementary Table 3). Agreement between the
two judges is not a guarantee of correctness: judges from different
families can agree on the same error, as the human-definition and
condition tests show. The intact control rows and the post-release
re-reads were labelled by AI models of the same families as the judges,
so acceptance rates on them measure agreement among AI readers, not
accuracy against an independent standard. Only the altered rows have
answers fixed by construction, and the only answer keys not made by our
own pipeline are human references, which cover a small part of the map.
Both judges are LLMs and may share blind spots that the planted rows do
not cover, and the planted rows say how a judge handles known kinds of
error, not how often it fails on others. The judges are called through
interfaces that name a model family without a dated version, so rounds
are traceable through the model identifiers we requested and recorded
but cannot be reproduced exactly. The thresholds are point thresholds on
small planted sets (8, 4 and 6 rows per kind, and, from 29 October, at
most 2 wrong rows among 20 re-read), so passing a round bounds a judge's
miss rate only loosely, and a rule set on a lower confidence bound would
be stricter. Specialist input so far comes from one person, which makes
each answer a candidate rule and not a consensus. Within MXenes the map
leans towards titanium carbides, and values reported only in figures or
supplementary files are under-represented.

The procedure transfers because the field definitions are the one part
that changes, but it did not transfer everywhere. In perovskite solar
cells it did not reach agreement with a human-curated database whose
recording rules differed from ours (Supplementary Note 7). We expect the
same loop to be useful wherever extracted tables are reused by people
who did not build them, and we see two next steps: extending the
mass-loading field to the other families and adding similar context
fields so that cross-family comparisons can be matched, and drawing
specialist answers from more than one person.

\section{4 Methods}\label{methods}

\subsection{4.1 Corpus}\label{corpus}

We used full texts that can be read without a subscription, retrieved
through Europe PMC where possible, and added PDFs obtained by the
authors for papers that review articles cite as field-defining. Licences
were checked per paper. Quotations from papers without a confirmed open
licence are short and will be removed at the request of the rights
holder, and value tables are released under CC BY 4.0.

\subsection{4.2 Extraction}\label{extraction}

For each paper an LLM (Claude in earlier rounds and GPT through the
Codex command-line tool in later ones; Table 1) returns values
(property, number, unit, conditions, sample name, mass basis and cell
type) and recipes for up to four samples, and every field carries a
quotation. Before judging, code checks that the quotation occurs in the
full text after whitespace normalisation and that the first number in
the value field appears in the quotation; rows that fail stop there. The
model identifier requested for each call is recorded with the round
where a log was kept (Data availability). Most extraction and judging
ran through fixed-price subscription command-line tools; some rounds ran
through the provider's batch interface instead, at an estimated cost of
about US\$310 in total over all rounds. A ledger of all rounds (passed,
failed and invalid, with reasons, number of calls and wall-clock time)
is given in Supplementary Table 1.

\subsection{4.3 Judges and release rule}\label{judges-and-release-rule}

Two judges, Claude and GPT through the Codex command-line tool, read the
full text and label each row (the pipeline agent, a Claude model run as
an AI coding assistant, ran the rounds and helped draft and check this
manuscript; the authors checked and take responsibility for the text);
they start together and cannot see each other's output. Each row then
receives one mark: wrong if either judge marks it wrong; otherwise
partly supported if either judge marks a name field (composition or
sample) missing while both confirm the value; otherwise supported if
both support it; otherwise unresolved. Only supported rows are released.
A property round counts if, over its extracted rows (controls and rows
stopped by the quotation check excluded), supported plus partly
supported is at least 80\%, wrong is at most 10\%, partly supported is
at most 20\% and there are at least 30 rows. A recipe round counts if at
least 85\% of its rows are supported by both judges. In addition, each
judge must pass every planted kind (in property rounds, at least 7 of 8
changed rows marked wrong, 3 of 4 blanked rows marked missing and 5 of 6
intact rows supported). After each passing round, 20 released rows are
drawn at random with a fixed seed and re-read against the source by the
pipeline agent. From 29 October the round card also required at most 2
wrong rows among the 20 re-read; no round has failed that condition so
far.

\subsection{4.4 Planted rows}\label{planted-rows}

A recipe step that omits a material-changing operation counts as wrong
even when the rest is stated, because it would not reproduce the sample;
washing, drying and measurement steps are not used for this kind.
Planted rows carry the same kind of identifier as real rows and are
shuffled with them, the source rows from which controls were built are
judged in a separate batch so that the judges cannot compare a control
with its original, and answer keys are stored where the judges cannot
read them. The extractor model changed over time (Table 1); within a
round, extractor and judges are fixed.

\subsection{4.5 Error audit of the released
map}\label{error-audit-of-the-released-map}

The sampling frame was every value on the public map, read from the page
files that the site serves, including values shown only outside the
default view; MXene values that the map itself marks as judged wrong
were excluded, because the page already tells the reader they are wrong.
The frames held 6,002 MXene, 12,448 graphene, 4,677 MOF, 1,524 COF,
1,616 TMD and 354 phosphorene values in the first measurement and 5,998,
12,446, 4,672, 1,523, 1,615 and 351 in the second, and the file hashes
and repository commit were recorded at the draw. Fifty values were drawn
without replacement from each family (seed 20261213 for the first
measurement and 20261214 for the second; in the second, one random
generator was used for all families in a fixed order). Thirteen values
appeared in both samples. Readers received the fields shown on the map
(value, unit, property, sample, the conditions shown and the quoted
sentence) and the full text, but not our verdicts, the round or the
reason a row was sampled. GPT read all 300 values in each measurement.
Fresh Claude agents re-read every value that GPT marked wrong or
undecidable and ten values per family that GPT accepted, drawn with the
same seed, in shuffled packets without labels. In the first measurement
the pipeline agent saw GPT's verdicts on three rows before the re-read
was complete; these rows are listed in the review package. Rates are the
share of judged values that were wrong; values that could not be judged
are excluded and both extremes are reported. Family rates carry
Clopper--Pearson 95\% intervals, and the map-wide rate is the
frame-weighted mean of family rates with a 95\% interval from 10,000
bootstrap resamples within families; the conservative bound is the
frame-weighted mean of the family upper limits. A family with no wrong
value in its sample adds zero to every resample, so the bootstrap
interval understates the uncertainty of such families (graphene and COFs
in the second measurement, 52.5\% of the frame); the conservative bound
does not. Each design was committed before any value of that measurement
was read (review package).

For the baseline comparison, the population was every real (not planted)
row of the passing property rounds for which both judges' verdict files
and a stored answer key existed (73 rounds and 35,788 rows; of the 31
rounds excluded, 20 had no stored key, 9 kept their verdicts in an older
file format that the population script does not read, and 2 lay outside
the maps). A row that appears in two rounds (a re-judged round) is
counted in each. Rows were grouped by the two judges' verdicts (both
supported, 33,260; Claude only, 926; GPT only, 1,030; neither, 572), and
60 rows per group were drawn with a fixed seed (20261215). Readers
received the extracted fields and the full text, but not the group, the
judges' verdicts or the round, with rows from all groups shuffled into
packets. GPT read all 240 rows; eight fresh Claude agents read 30 rows
each. One Claude agent stated and applied a rule not in the instructions
(to prefer the results text over the abstract and conclusions), and the
Claude agents shared a temporary folder, so they may have seen each
other's working files; we did not check whether they did. The two
readers' answers were combined by a table fixed before reading, with no
final decision by the pipeline agent. Rule error rates weight group
rates by group size; intervals come from 10,000 bootstrap resamples
within groups, together with a conservative bound that weights
Bonferroni-adjusted one-sided Clopper--Pearson limits; differences
between rules are paired within the same resamples. Rows that could not
be judged are excluded from the denominator; one row (one reader) could
not be judged, and counting it either way changes no rate by more than
0.1 point. The design, including the thresholds for naming an effect,
was committed to version control before the sample was drawn and
reviewed once by GPT before any row was read.

\subsection{4.6 Pre-registration}\label{pre-registration}

Round cards, planted rows and answer keys are committed before judging,
and the commit hash is written into the result. We checked this order in
the version history by comparing the first commit of each round card
with the first commit of its judge outputs: of 125 property rounds with
a score file, the card came first in 119 and later in none; the
remaining 6 (five early sub-rounds and one re-judging round) could not
be matched to a card file. For re-judged rounds the first card of the
round is used, and the 13 recipe and linking rounds, whose cards use
another format, were not checked this way. Failed rounds keep their
thresholds and keys. Pairing rules for engine upgrades and the
cross-family comparison rule are committed before any of the values they
compare are inspected, and are not changed after the result.

\subsection{4.7 Sample linking}\label{sample-linking}

Values and recipes are matched by sample in a separate judged step with
its own planted controls (a recipe from another sample of the same
paper).

\subsection{4.8 Pairing old and new
values}\label{pairing-old-and-new-values}

Old rows are the specific-capacitance rows (F g\textsuperscript{−1}) of
the map at a fixed commit, and new rows are the F g\textsuperscript{−1}
rows of the re-measured round, with exact duplicates merged. A pair
requires the same paper and a shared 40-character run of normalised
quotation text (lower case, letters and digits only); property and unit
are fixed by this restriction, but conditions, mass basis and cell type
are not required to match. When several new rows qualify, they are
narrowed by sample-name match, and remaining ties count as ambiguous.
Each old row receives at most one partner, and a new row may serve more
than one old row. Two values agree when they are written identically or
when \textbar old − new\textbar/\textbar old\textbar{} ≤ 1\% (old value
non-zero, values compared as written without unit conversion). Agreement
is counted over pairs and the unpaired share over old rows minus
ambiguous rows; with no pairs the comparison is undecidable. The
criteria were agreement ≥90\%, unpaired old rows ≤15\% and an
undecidable verdict when ambiguous rows outnumber pairs.

\subsection{4.9 Cross-family comparison}\label{cross-family-comparison}

Values enter the comparison only if they are three-electrode values
normalised to active-material mass, from rounds that passed. For each
cell (pure or composite electrode × acidic, alkaline or neutral
electrolyte), family medians are compared, and a difference is named
only when both families have at least ten papers in the cell and a
supporting estimate (all mass bases) points in the same direction.

\subsection{4.10 Human references}\label{human-references}

We used one external human-labelled set (PV600, perovskite band
gaps)\textsuperscript{37} and short rule questions answered by
specialists. The judges are asked whether the source supports a row, not
whether the row meets a human inclusion rule; inclusion rules enter as
boundary notes in the round card and as specialist answers. Of the 45
PV600 outputs that matched no label, the pipeline agent read each
against the source and classed 10 as our errors (another energy level, a
table number or a value of a non-target sample), 19 as band gaps of the
target material that the labels appear to omit and 16 as definition
boundaries (doped or mixed variants, other phases, surfaces or changed
calculation conditions); this is one AI reader on the extracting side,
not an independent adjudication, and the 45 rows are listed in
Supplementary Data 1.

\section{Data availability}\label{data-availability}

For peer review, the material described in this section and under Code
availability is provided to the editor and referees through a private
link. It includes, for every passing round used in this article, the
instructions given to the language models, the row fields each judge
received, the extraction outputs and the final verdicts of both judges,
with the requested model identifier and the date of each run (the model
and a run date from logs or, where no log was kept, from the date the
verdict file entered version control are recorded for 88 of 115 passing
rounds; for the remaining 27 (12 early MXene property rounds, 4
synthesis rounds in other families, both counted among the property
rounds, and 11 MXene recipe and linking rounds), no model identifier was
recorded). The identifiers are those we requested; the services did not
return a dated model version. The source texts are identified by DOI or
PMCID but not included, and the judges' tool traces, which contain
passages of the source texts, are not included for the same licensing
reason. It also includes the sampled rows, both readers' verdicts and
the scoring code for the two map-wide error audits and the baseline
comparison.

The Evidence-Linked Materials Map (maps, family pages and source
sentences) is public at \url{https://songt-50.github.io/mxene-atlas/} (the
address keeps the name of its first, MXene part). Round cards, answer
keys and results are under version control with the commit hash of each
pre-registration; a frozen copy is in the review package and will be
deposited in Zenodo with a DOI on acceptance.

\section{Code availability}\label{code-availability}

The code in the review package is a copy of the working code with local
file paths replaced by relative paths and comments written in Korean
removed; Korean remains in the interface text of the bilingual map and
in some instructions given to the models, which are kept as used; the
scripts that compute the error audits and the baseline comparison run on
the files in the package.

A reproduction package with the scripts and inputs that recompute the
engine-upgrade pairing result is in the review package and will be
deposited in Zenodo with a DOI on acceptance. The extraction and judging
instructions, the round automation code, the rules used to build planted
rows and the sample-linking rules are central to the method; they are in
the review package for the editor and referees and are not publicly
released. So that a release decision can be checked end to end without
calling the hosted models again, one frozen round (its instructions,
planted rows and answer key, the raw outputs of both judges, the code
that turns them into the released table, and 223 of its 229 source
texts, those with an open licence) is also in the review package;
rescoring it end to end also needs the other six texts, which are listed
in the package and can be read in Europe PMC.

\section{Acknowledgements}\label{acknowledgements}

This work received no specific funding. LLMs (Claude, Anthropic; GPT
through Codex, OpenAI) were used as extractors and judges as described
in Methods; an AI coding assistant was used to run the pipeline, to
re-read released rows and to help draft and check this manuscript. All
statements and numbers were checked by the authors against the result
files.

\section{Author contributions}\label{author-contributions}

T.-E.S. conceived the study, built the pipeline, ran the analyses and
wrote the manuscript. M.M. advised on the materials-science definitions
and domain rules, reviewed the released data and revised the manuscript.
Both authors approved the final version.

\section{Competing interests}\label{competing-interests}

The authors declare no competing interests.

\section{Figure legends}\label{figure-legends}

\textbf{Figure 1 \textbar{} The release loop and what it has released.}
a, Each round passes through seven steps; the shaded strips follow one
released row, taken from the sentence ``The capacitances of MXene and
NMC were 230 and 227 F g\textsuperscript{−1}, respectively.''
(doi:10.1039/d2ra06817f), which gives
Ti\textsubscript{3}C\textsubscript{2} at 230 F g\textsuperscript{−1} in
3 M KOH in a three-electrode cell. (1) The round card (thresholds,
random seed and kinds of planted row) is committed to version control
before anything runs; the planted rows and their answer key are
committed before judging. (2) An LLM extracts values (property, unit,
conditions, sample name, mass basis and cell type) and recipes, each
with a quotation. (3) Code checks that every quotation occurs in the
full text; rows that fail stop here. (4) Planted rows with known answers
are added, unlabelled and shuffled with real rows. (5) Two judges from
different model families read the paper at the same time without seeing
each other's answers. (6) Rows receive marks, and the round counts only
if every planted kind meets its threshold for both judges; a row is
released only if both judges support it. (7) Twenty released rows are
drawn at random and re-read against the source. A missed threshold for
any planted kind means no score, no released rows and an unchanged card.
b, MXene values on the public map by transition metal M (6,032 values
from 1,002 papers; map of 3 December 2026); a solid solution counts
under each of its metals, and 64 values have no metal recorded. c,
Released values on the public maps by material family (Supplementary
Table 2). Maps as built on 3 December 2026.

\includegraphics[width=1\linewidth,height=\textheight,keepaspectratio]{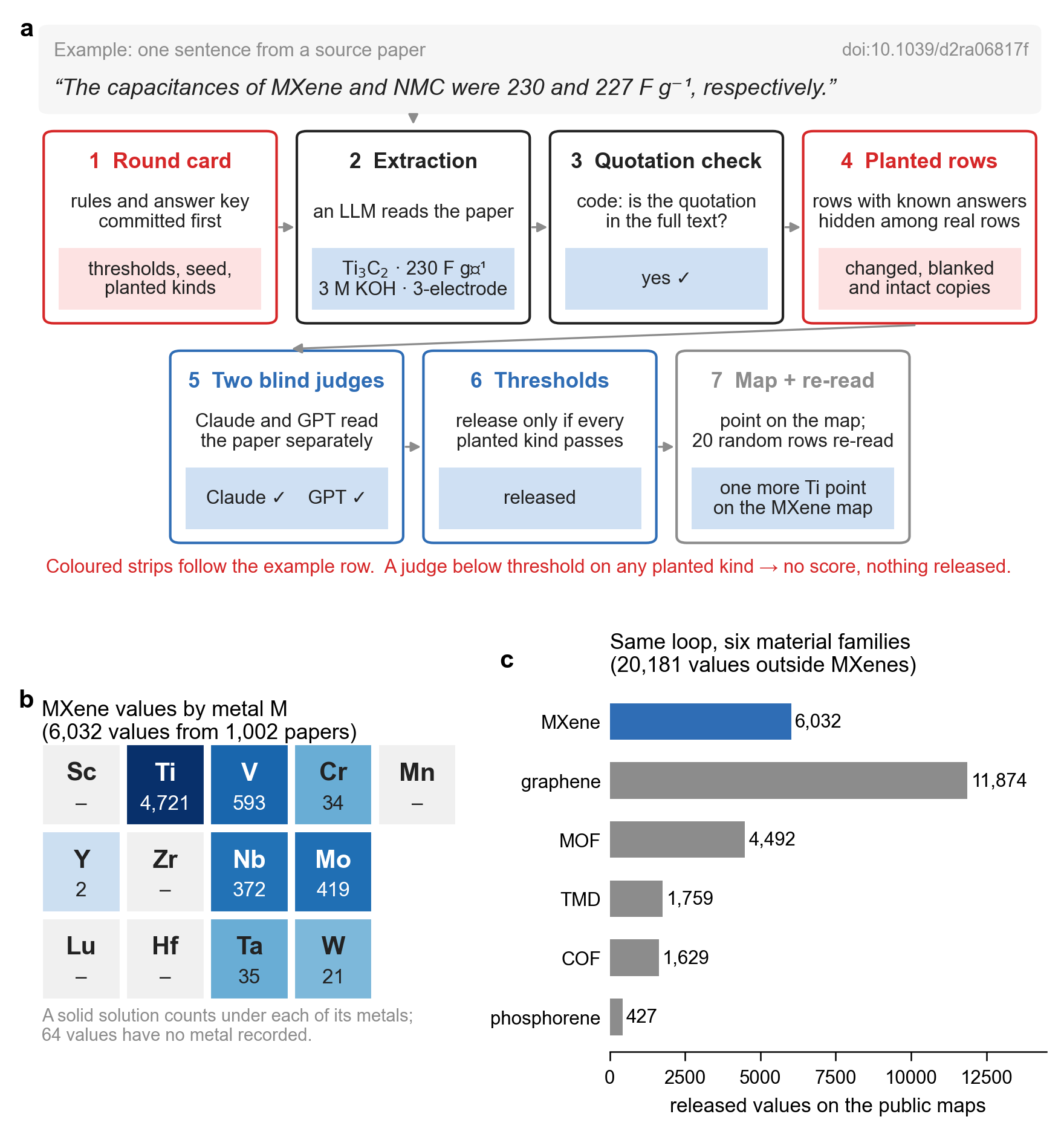}

\textbf{Figure 2 \textbar{} Planted rows: what they are and how often
the judges caught them.} a, Copies of real rows, some changed on
purpose, are added to every round without telling the judges; the answer
key is committed before judging, and a round is released only if both
judges classify enough rows of each kind correctly. b, Results over 102
property rounds that used the standard planted kinds (version of 3
December 2026): share of planted rows judged correctly by both judges,
by kind; coloured segments show rows that only one judge got right or
that both got wrong, and the numbers give rows judged correctly by both
/ all planted rows of that kind. ``Number changed'' pools every kind
that replaces the value. Of 1,446 planted errors, at least one judge
caught 1,445; both judges supported 591 of 612 unchanged copies. The
horizontal axis starts at 80\%. Planted rows measure known kinds of
error only, and rows built from related sources are not independent
trials (Supplementary Note 2).

\includegraphics[width=1\linewidth,height=\textheight,keepaspectratio]{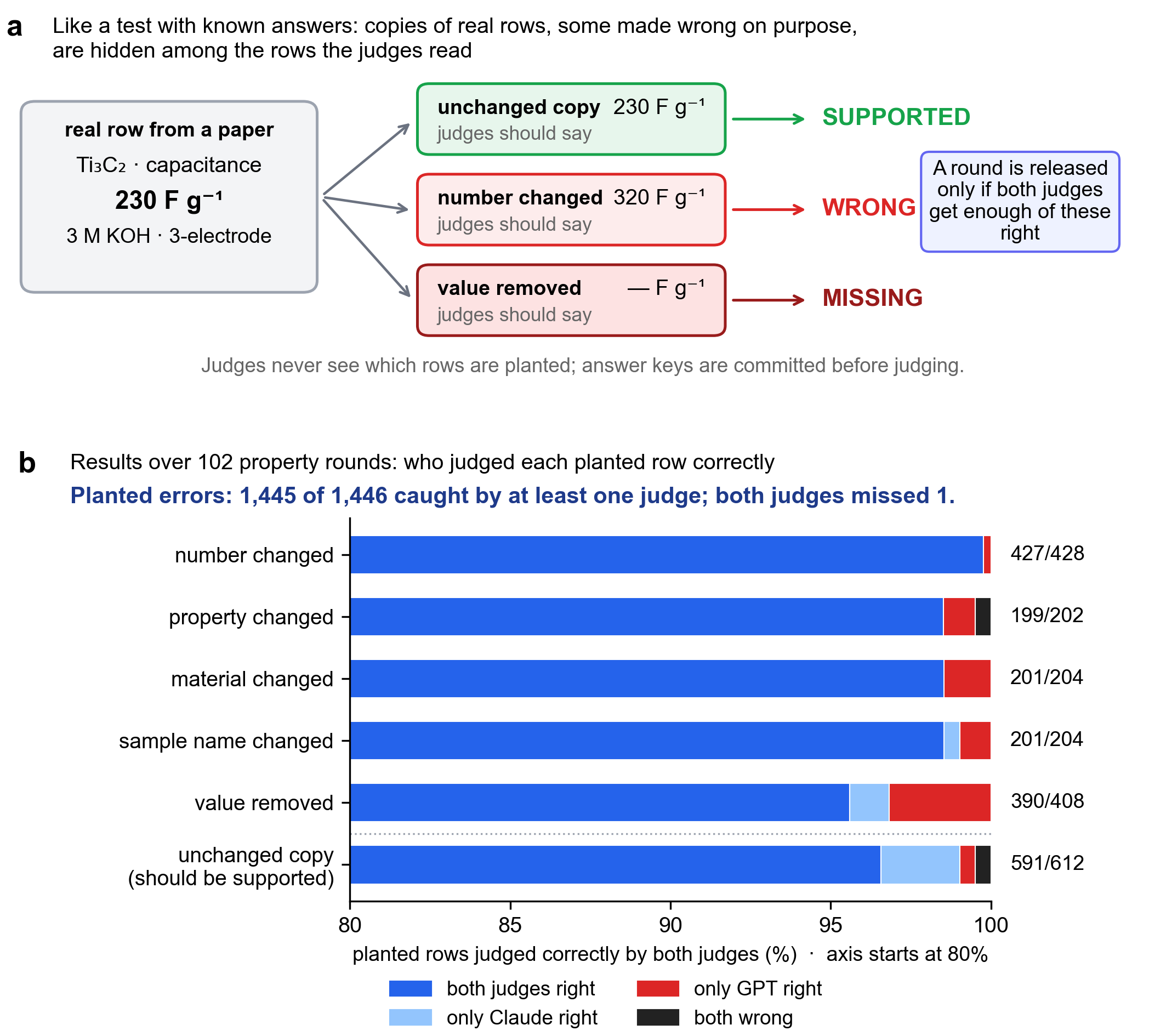}

\textbf{Figure 3 \textbar{} What one released value is linked to, from a
single sentence to six material families.} a, The public map with all
six families shown: MXene at the centre, with graphene, TMD,
phosphorene, MOF and COF around it. Gold lines join the same property
measured in different families. b, The links of one released value
(redrawn; the row followed in Fig. 1): its material, property,
measurement conditions, and the paper and sentence it was taken from.
Through the property it joins the values of the same property in the
other families (numbers are released values). c, The same structure on
the MXene map: the capacitance node with the samples that carry a
capacitance value, their sample form and delamination route, and gold
lines leaving towards the capacitance nodes of other families. d,
Selecting that property lists every released value in all six families
on one logarithmic axis; each dot opens its source sentence. Electrolyte
and cell type are mixed in this panel, so it shows coverage and spread,
not which electrode is better (the matched comparison is Fig. 5). e,
Links between families: values measured on composites of two families
and properties recorded under the same definition (counts as labelled on
the public page). Panels a and c--e are screenshots of the public pages
taken on 3 December 2026 with interface buttons hidden; no value was
edited.

\includegraphics[width=1\linewidth,height=\textheight,keepaspectratio]{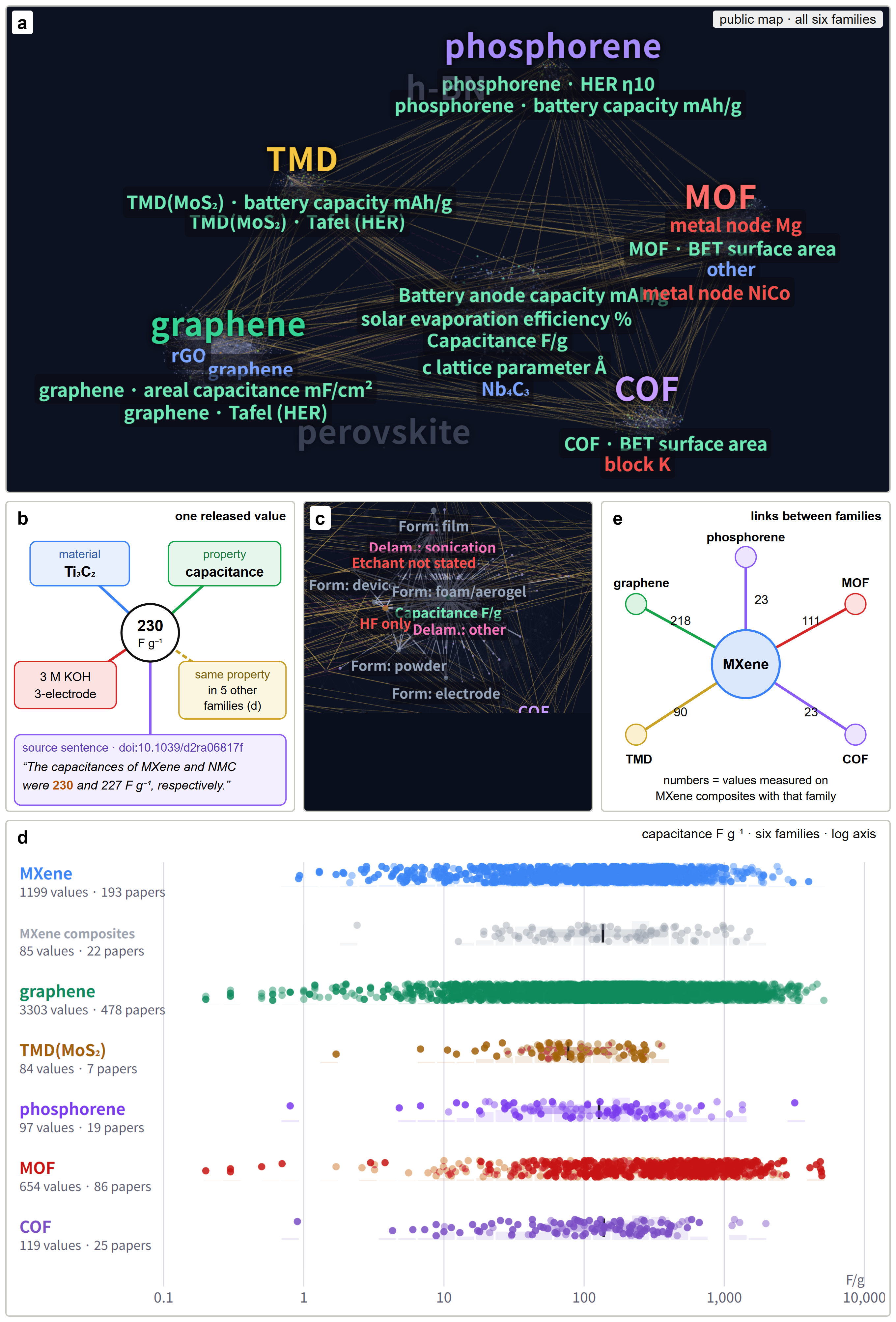}

\textbf{Figure 4 \textbar{} Where released values sit on the periodic
table, and where the map is still empty.} a, MXene values placed on the
cell of their transition metal; each tower is one composition and its
height is the number of released values. Fog marks cells with no
released value in this map (Zr, Hf and Sc are labelled 0 values on the
page; the Ti cell is labelled 4,451). This page places solid solutions
(215 values) on a cell of their own, whereas Fig. 1b counts them under
each of their metals, so the Ti totals differ. b, The same view for MOFs
by metal node (hexagonal towers). COFs and graphene have no metal to
place and are not shown. Tower height counts values that passed the
release rule; it is not a measure of how good a material is, and an
empty cell means that this map holds no value yet, not that no paper
exists. Screenshots of the public explorer page taken on 3 December 2026
with interface buttons hidden.

\includegraphics[width=1\linewidth,height=\textheight,keepaspectratio]{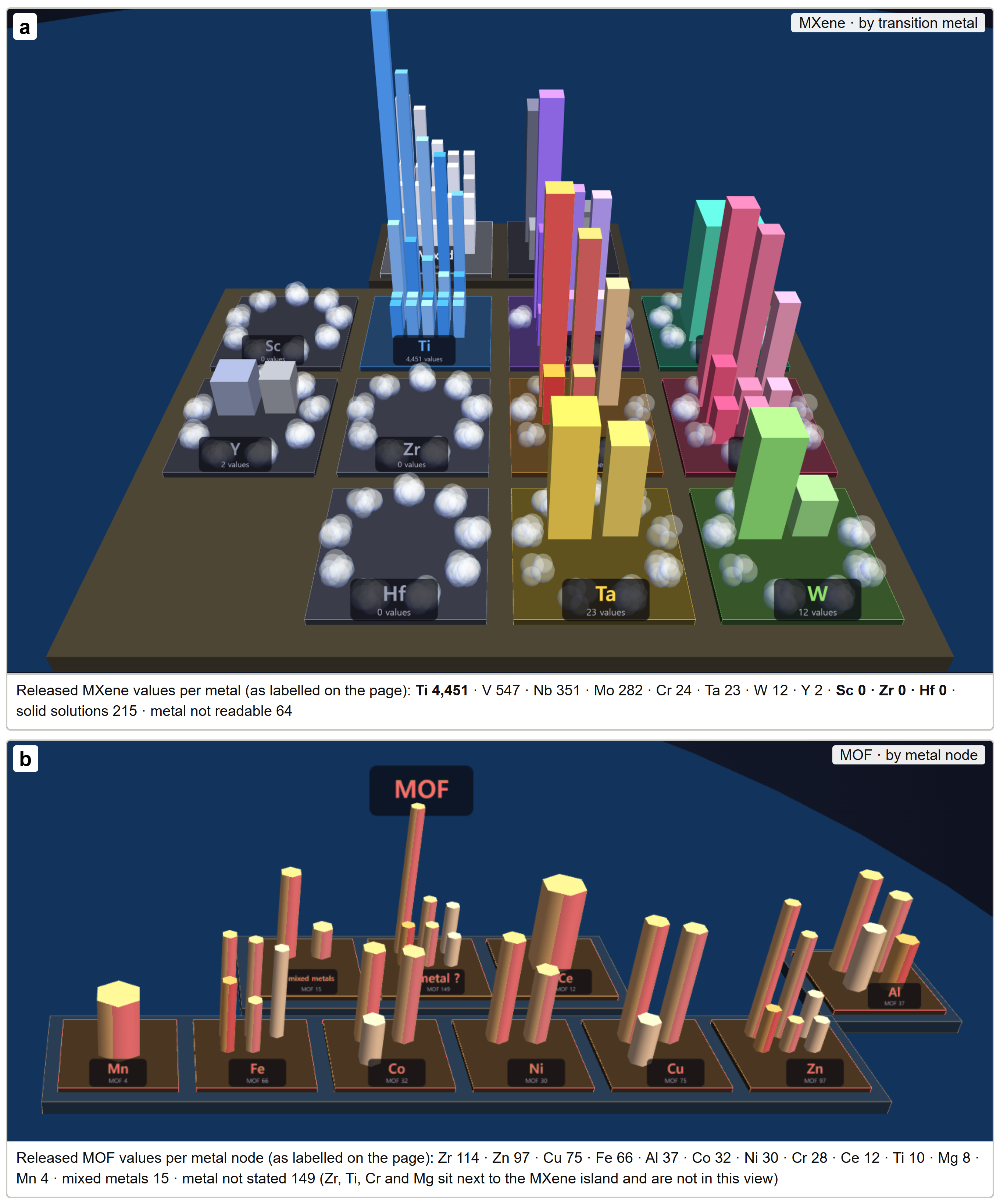}

\textbf{Figure 5 \textbar{} Cross-family comparison of specific
capacitance and where it is not yet possible.} Cells are electrode type
(pure or composite) × electrolyte (acidic, alkaline, neutral); numbers
give the papers contributing three-electrode, active-mass-normalised
values for each family. Shaded cells meet the pre-registered minimum of
ten papers. Of the 30 family-pair comparisons with data on both sides,
five met the minimum, and one difference could be stated (median for
MOFs 2.8 times that for graphene, pure electrodes, alkaline
electrolyte); no interval was estimated and the comparison is not
adjusted for mass loading. Medians (F g\textsuperscript{−1}) are shown
under the paper counts. Counts are from the maps of 2 November 2026;
values released since then are not included.

\includegraphics[width=1\linewidth,height=\textheight,keepaspectratio]{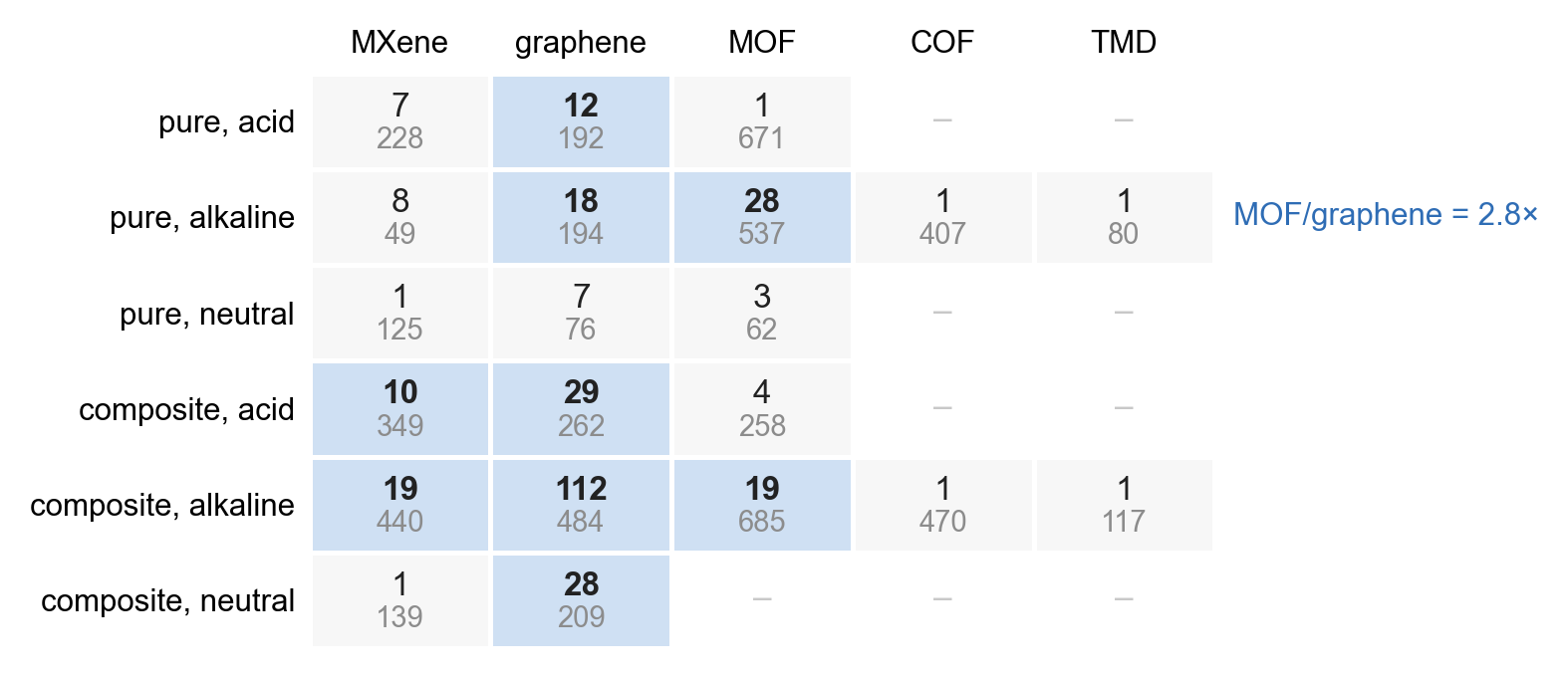}

\textbf{Table 1 \textbar{} Selected passing rounds (most recent per
material and property).}

{\def\LTcaptype{none} 
\begin{longtable}[]{@{}
  >{\raggedright\arraybackslash}p{(\linewidth - 14\tabcolsep) * \real{0.1408}}
  >{\raggedright\arraybackslash}p{(\linewidth - 14\tabcolsep) * \real{0.2535}}
  >{\raggedright\arraybackslash}p{(\linewidth - 14\tabcolsep) * \real{0.0986}}
  >{\raggedleft\arraybackslash}p{(\linewidth - 14\tabcolsep) * \real{0.0986}}
  >{\raggedleft\arraybackslash}p{(\linewidth - 14\tabcolsep) * \real{0.0986}}
  >{\raggedleft\arraybackslash}p{(\linewidth - 14\tabcolsep) * \real{0.0986}}
  >{\raggedleft\arraybackslash}p{(\linewidth - 14\tabcolsep) * \real{0.0986}}
  >{\raggedleft\arraybackslash}p{(\linewidth - 14\tabcolsep) * \real{0.1127}}@{}}
\toprule\noalign{}
\begin{minipage}[b]{\linewidth}\raggedright
Family
\end{minipage} & \begin{minipage}[b]{\linewidth}\raggedright
Property
\end{minipage} & \begin{minipage}[b]{\linewidth}\raggedright
Round
\end{minipage} & \begin{minipage}[b]{\linewidth}\raggedleft
\emph{n} rows
\end{minipage} & \begin{minipage}[b]{\linewidth}\raggedleft
Both (\%)
\end{minipage} & \begin{minipage}[b]{\linewidth}\raggedleft
Claude
\end{minipage} & \begin{minipage}[b]{\linewidth}\raggedleft
GPT
\end{minipage} & \begin{minipage}[b]{\linewidth}\raggedleft
Re-read
\end{minipage} \\
\midrule\noalign{}
\endhead
\bottomrule\noalign{}
\endlastfoot
MXene & Synthesis recipe & CH2-J4 & 261 & 92.0 & 32/32 & 32/32 & n.r. \\
MXene & Value--sample link & CH3c-J & 333 & 91.6 & 40/40 & 40/40 &
n.r. \\
MXene & Processing step & CH6-P & 291 & 94.5 & 23/23 & 23/23 & 0 \\
MXene & Several properties & P38 & 100 & 93.0 & 22/22 & 22/22 & 1 \\
MXene & Capacitance* & B3 & 1,493 & 94.2 & 20/20 & 20/20 & 0 \\
Graphene & HER & G1 & 403 & 87.8 & 19/20 & 20/20 & 0 \\
Graphene & Capacitance & G4 & 5,240 & 91.3 & 20/20 & 19/20 & 0 \\
Graphene & Battery capacity & G5 & 5,560 & 90.1 & 20/20 & 20/20 & 2 \\
TMD & HER & T1 & 459 & 96.3 & 20/20 & 20/20 & 0 \\
TMD & Battery capacity & T2 & 814 & 97.4 & 20/20 & 20/20 & 1 \\
Phosphorene & Battery capacity & BP1 & 153 & 95.4 & 20/20 & 20/20 & 0 \\
MOF & Capacitance & M8 & 886 & 94.0 & 20/20 & 20/20 & 2 \\
MOF & Drug loading & D1 & 2,365 & 90.4 & 20/20 & 20/20 & 2 \\
\end{longtable}
}

\emph{n} rows, rows extracted in the round; Both, share of rows
supported by both judges; Claude and GPT, planted rows classified
correctly by each judge; Re-read, wrong rows among 20 released rows
re-read against the source (n.r., not run: the re-read was introduced on
22 October). *Re-measured with the upgraded engine. Extractor: GPT
through Codex for B3, M8, G4, T1, G1, G5, T2, BP1 and D1; Claude for the
others. HER, hydrogen evolution reaction; TMD, transition-metal
dichalcogenide (MoS\textsubscript{2} in T1).

\section{References}\label{references}

\begin{enumerate}
\def\labelenumi{\arabic{enumi}.}
\tightlist
\item
  Polak, M. P. \& Morgan, D. Extracting accurate materials data from
  research papers with conversational language models and prompt
  engineering. Nat. Commun. 15, 1569 (2024).
\item
  Dagdelen, J. et al.~Structured information extraction from scientific
  text with large language models. Nat. Commun. 15, 1418 (2024).
\item
  Zheng, Z. et al.~ChatGPT chemistry assistant for text mining and the
  prediction of MOF synthesis. J. Am. Chem. Soc. 145, 18048--18062
  (2023).
\item
  Swain, M. C. \& Cole, J. M. ChemDataExtractor: a toolkit for automated
  extraction of chemical information from the scientific literature. J.
  Chem. Inf. Model. 56, 1894--1904 (2016).
\item
  Kononova, O. et al.~Text-mined dataset of inorganic materials
  synthesis recipes. Sci. Data 6, 203 (2019).
\item
  Huang, S. \& Cole, J. M. A database of battery materials
  auto-generated using ChemDataExtractor. Sci. Data 7, 260 (2020).
\item
  Dong, Q. \& Cole, J. M. Auto-generated database of semiconductor band
  gaps using ChemDataExtractor. Sci. Data 9, 193 (2022).
\item
  Bran, A. M. et al.~Augmenting large language models with chemistry
  tools. Nat. Mach. Intell. 6, 525--535 (2024).
\item
  Kang, Y. \& Kim, J. ChatMOF: an artificial intelligence system for
  predicting and generating metal-organic frameworks using large
  language models. Nat. Commun. 15, 4705 (2024).
\item
  Glasby, L. T. et al.~DigiMOF: a database of metal--organic framework
  synthesis information generated via text mining. Chem. Mater. 35,
  4510--4524 (2023).
\item
  Shang, L. et al.~LLMs-powered accurate extraction, querying and
  intelligent management of literature derived 2D materials data.
  Preprint at \url{https://arxiv.org/abs/2511.20691} (2025).
\item
  Lederbauer, M. et al.~LeMat-Synth: a multi-modal toolbox to curate
  broad synthesis procedure databases from scientific literature.
  Preprint at \url{https://arxiv.org/abs/2510.26824} (2025).
\item
  Rameshbabu, K. et al.~From papers to property tables: a priority-based
  LLM workflow for materials data extraction. Preprint at
  \url{https://arxiv.org/abs/2604.07584} (2026).
\item
  Chandrasekhar, A., Barati Farimani, O., Sharma Meda, R. \& Barati
  Farimani, A. Material Database Agent: a multimodal agentic framework
  for scientific literature mining. Preprint at
  \url{https://arxiv.org/abs/2605.04278} (2026).
\item
  Cheung, J. J. et al.~PolyIE: a dataset of information extraction from
  polymer material scientific literature. Preprint at
  \url{https://arxiv.org/abs/2311.07715} (2023).
\item
  Foppiano, L. et al.~Mining experimental data from materials science
  literature with large language models: an evaluation study. Preprint
  at \url{https://arxiv.org/abs/2401.11052} (2024).
\item
  Chong, C. et al.~LitXBench: a benchmark for extracting experiments
  from scientific literature. Preprint at
  \url{https://arxiv.org/abs/2604.07649} (2026).
\item
  Rathore, C. P. et al.~Evaluating LLMs for zeolite synthesis event
  extraction (ZSEE): a systematic analysis of prompting strategies.
  Preprint at \url{https://arxiv.org/abs/2512.15312} (2025).
\item
  Ning, W. et al.~Optimizing data extraction from materials science
  literature: a study of tools using large language models. Preprint at
  \url{https://arxiv.org/abs/2512.09370} (2025).
\item
  Dev, S. et al.~Judge Reliability Harness: stress testing the
  reliability of LLM judges. Preprint at
  \url{https://arxiv.org/abs/2603.05399} (2026).
\item
  Zheng, L. et al.~Judging LLM-as-a-judge with MT-Bench and Chatbot
  Arena. Preprint at \url{https://arxiv.org/abs/2306.05685} (2023).
\item
  Verga, P. et al.~Replacing judges with juries: evaluating LLM
  generations with a panel of diverse models. Preprint at
  \url{https://arxiv.org/abs/2404.18796} (2024).
\item
  Chang, S. et al.~Four ledgers, not one score: responsible
  communication of LLM-judge calibration in biomedical ML. Preprint at
  \url{https://arxiv.org/abs/2609.15015} (2026).
\item
  Wang, J. A registry-bound LLM pipeline for evidence-grounded trait
  extraction across tropical plants, aquatic species, and exotic pets.
  Preprint at \url{https://arxiv.org/abs/2606.00994} (2026).
\item
  Wang, X., Raj, A., Luebbe, M., Wen, H. et al.~Reliable end-to-end
  material information extraction from the literature with
  source-tracked multi-stage large language models. Preprint at
  \url{https://arxiv.org/abs/2510.05142} (2025).
\item
  Nosek, B. A. et al.~The preregistration revolution. Proc. Natl Acad.
  Sci. USA 115, 2600--2606 (2018).
\item
  Naguib, M. et al.~Two-dimensional nanocrystals produced by exfoliation
  of Ti3AlC2. Adv. Mater. 23, 4248--4253 (2011).
\item
  VahidMohammadi, A., Rosen, J. \& Gogotsi, Y. The world of
  two-dimensional carbides and nitrides (MXenes). Science 372, eabf1581
  (2021).
\item
  Haastrup, S. et al.~The Computational 2D Materials Database:
  high-throughput modeling and discovery of atomically thin crystals. 2D
  Mater. 5, 042002 (2018).
\item
  Mounet, N. et al.~Two-dimensional materials from high-throughput
  computational exfoliation of experimentally known compounds. Nat.
  Nanotechnol. 13, 246--252 (2018).
\item
  Ma, Y. et al.~MXLLM: an integrated literature-to-experiment framework
  for MXene electromagnetic absorbers. J. Alloys Compd. 1082, 191306
  (2026).
\item
  Hashimoto, Y., Jia, X., Li, H. \& Tomai, T. A materials map
  integrating experimental and computational data via graph-based
  machine learning for enhanced materials discovery. APL Mach. Learn. 3,
  036104 (2025).
\item
  Hu, J. et al.~MaterialsAtlas.org: a materials informatics web app
  platform for materials discovery and survey of state-of-the-art. npj
  Comput. Mater. 8, 65 (2022).
\item
  Song, T.-E. Cross-context review: improving LLM output quality by
  separating production and review sessions. Preprint at
  \url{https://arxiv.org/abs/2603.12123} (2026).
\item
  Hanley, J. A. \& Lippman-Hand, A. If nothing goes wrong, is everything
  all right? JAMA 249, 1743 (1983).
\item
  Goren, A., Bao, Z., Martinez Lozano, J. P. \& Allen, C. A formulation
  dataset of poly(lactide-co-glycolide) nanoparticles for small molecule
  delivery. Mendeley Data \url{https://doi.org/10.17632/sbjf5csrdm.1} (2025).
\item
  Sipilä, M. et al.~Annotated textual dataset PV600 of perovskite
  bandgaps for information extraction from literature. Sci. Data 12,
  1401 (2025).
\item
  Song, T.-E. When does a second model help? Cross-model review in LLM
  verification. Preprint at \url{https://arxiv.org/abs/2610.01471} (2026).
\item
  Jacobsson, T. J. et al.~An open-access database and analysis tool for
  perovskite solar cells based on the FAIR data principles. Nat. Energy
  7, 107--115 (2022).
\end{enumerate}

\clearpage

\section{Electronic Supplementary
Information}\label{electronic-supplementary-information}

Reference numbers refer to the reference list of the main article.
Supplementary Table 1 (ledger of judged rounds) and Supplementary Data 1
are provided as ancillary files of this arXiv record.

\subsection{Supplementary Notes}\label{supplementary-notes}

\textbf{Supplementary Note 1 \textbar{} Composition balance, the largest
MXene round and recipe coverage.} The largest MXene round re-extracted
MXene capacitance from 251 candidate papers with a new engine version
that records each value's mass basis (active material, electrode or
device) and whether it was measured in a three-electrode cell or in a
device: the 1,493 judged rows came from 149 of them; both judges
supported 1,407 (94.2\%), and nine were marked wrong by at least one
judge. On the public pages, every value links to its source sentence and
to the round that released it. The cross-family capacitance comparison
(Fig. 5) covers five families (MXene, graphene and MOFs, and COFs and
MoS\textsubscript{2} from two smaller rounds). On the MXene map of 3
December 2026, three quarters of the values (76\%) are for compositions
that begin with Ti, which partly reflects the field, where
Ti\textsubscript{3}C\textsubscript{2}T\textsubscript{x}
dominates\textsuperscript{28}, and partly the order in which papers were
collected. To test whether the map answers the questions a materials
scientist would ask, we fixed 20 questions (for example, which etching
route gives the most conductive free-standing film) and checked, for the
three top-ranked rows of each question, whether the map also shows how
that sample was made. This share was 81.7\% on 28 October 2026 and
72.9\% on 6 November (70.8\% if the recipe must belong to the same
sample), the last time it was measured. Earlier it had fallen from
83.3\% to 80.0\% when values from a newly added composite family,
extracted without recipes, entered the top ranks, a reminder that
widening a map and linking its recipes have to advance together.

\textbf{Supplementary Note 2 \textbar{} Judges, planted rows and split
decisions.} Small planted sets bound a judge's miss rate only loosely:
catching all eight planted rows of one kind is compatible with a miss
rate of up to about 31\% for that kind (exact one-sided 95\% bound, if
the eight are treated as independent trials, which rows built from
related sources may not be). In one test of 12 planted rows whose value
differed from the true row only in a measurement condition (for example,
current density or temperature), both judges caught 5 and missed the
same 7, because the condition lay outside what they had been asked to
check; the second judge added nothing until the condition was moved
inside the judged row. Counted over all 102 rounds that used the
standard planted kinds, the two judges together missed 1 of 1,446
planted errors. GPT alone would have missed 7 and Claude alone 22. The
price was 21 of 612 correct planted rows rejected, and 5 rounds that
could not be scored because one judge failed its own checks. These are
errors of kinds we planted, so the count says nothing about what the
second judge adds on errors we did not anticipate. Conversely, in the
three earlier GPT-extracted rounds for which this split was counted (B3,
M8 and G4), rows marked wrong by only one judge were split 83 (Claude)
to 96 (GPT), so the judge from the extractor's family was not the more
lenient one in those rounds. A split is also not a verdict: when the
pipeline agent read against the source 20 rows that Claude supported and
GPT did not from each of two rounds (MOF drug loading and the graphene
capacitance round G4), about half were real errors and half were correct
values (MOF drug loading: 6 wrong, 10 correct and 4 unclear; graphene
capacitance: 8, 10 and 2). The 13 wrong rows found by re-reading 200
released rows from the ten MOF and COF surface-area rounds (Results)
were removed, but the rows that were not re-read were not checked in
this way and probably contain errors at a similar rate, so wrong values
remain in the released MOF and COF surface-area data; in these rounds
the re-read was reported with each round and did not by itself withdraw
a round.

\textbf{Supplementary Note 3 \textbar{} Outside materials: drug carriers
and a human-curated PLGA table.} To see whether the loop works outside
materials, we applied it to 300 open-access papers on drug carriers
(liposomes, polymeric nanoparticles, micelles and similar carriers;
papers whose carrier was one of the families above were excluded),
changing only the field that names the carrier. The round passed the
same thresholds: both judges supported 2,727 of 2,947 rows (92.5\%),
each judge classified at least 21 of 22 planted rows correctly, and 1 of
20 released rows re-read against the source was wrong. We then compared
the same engine with a human-curated table of poly(lactide-co-glycolide)
nanoparticle formulations (433 rows from 59 papers)\textsuperscript{36}.
Only 13 of the 59 papers had full texts we could obtain without a
subscription; for these, the engine released a value within 2\% for the
same paper and property for 123 of the 124 encapsulation efficiencies in
the table (formulations were not paired, so a released value can match
more than one table row, and 97 of the 123 had two or more candidate
values). It matched 3 of the 124 drug-loading values, but 121 of those
124 values do not appear in the open full text, so that comparison
reflects how the table was built, not how well the values were
extracted. The comparison script initially failed to read values
reported with a standard deviation; we report the result after
correcting it (before the correction the script counted 46 of the 124
encapsulation efficiencies as matched; both results are kept in the
round record).

\textbf{Supplementary Note 4 \textbar{} Three further failures, the
audited map version and the review-article comparison.} The wrong-sample
audit in Results (1,767 of 3,962 recipe-linked values) refers to the map
version audited at the time (3,962 recipe-linked values). The
review-article comparison was counted after the parser fix described in
Results: 63 value claims from ten review articles could be matched to
the same original paper on the map: 48 agreed within 2\%, and each of
the other 15 was read against the original paper, 14 tracing to the
review itself (rounding, copying or a changed sample) and one to a value
the map had missed. \emph{Extracted text that nobody could read.} One
PDF had a broken font encoding, so its extracted text was a
letter-for-letter substitution of the original. The extractor still
returned 11 rows from it, the quotation check found each quotation in
that same text, and both judges supported all 11. We noticed only
because the sources of control rows are read by eye. A scan of 6,668
texts for the density of common English words flagged 29; three of them
were garbled in this way, and none of the three contributes a value to
the released tables. The scan works on whole documents and would miss a
PDF garbled on only some pages. The 11 rows were excluded by rule after
judging.

\emph{Instructions copied from another material.} Each new round starts
from a copy of an earlier round's instructions, with the material and
property definitions rewritten by hand. On one day, two copies carried
the wrong material across. A graphene photothermal round, copied from a
MoS\textsubscript{2} round, lost an exclusion that the earlier graphene
rounds had stated (graphene quantum dots and carbon dots made from
graphene are a different material), and 7 of its 59 extracted rows came
from such samples. A MOF membrane round, copied from a graphene round,
kept the graphene identity text in all three instruction files, and the
classifier admitted 4 of 49 papers. The judges were not the check that
could catch either: they are given the same definitions. The first was
found by reading the sources of control rows and the second by the
classifier's low yield, both before judging. The script that creates a
round now compares the copied files with the material of the template
and with the exclusions stated by earlier rounds of the same material,
and a round with a flagged line does not start until each line is fixed
or recorded as intended. Rerun on the two original copies, it flagged
both. The comparison works on words and would miss an exclusion that
earlier rounds expressed differently.

\emph{An error in the paper itself.} In the same photothermal round, one
paper gave temperature rises of 275 to 289 K. Another sentence of the
paper gave the same measurement as a rise of about 16 °C, which showed
that 273.15 had been added to a rise in degrees Celsius (289.15 = 16 +
273.15). Five rows carried such values, and each would have passed the
quotation check, because the value was copied faithfully from a source
that was wrong. We noticed it while reading a control row's source in
full. The extractor and judge instructions now exclude a temperature
rise written in kelvin in this range and keep the paper's own value in
degrees Celsius when it is given. Like the parsing error above, this is
an error that a row shares with its source, and only a reference outside
that one sentence could show it.

\textbf{Supplementary Note 5 \textbar{} Engine upgrade: the seven
differing pairs and shared rows.} Reading the seven that differed
against the source found no new extraction error: three were number
formats our parser could not read (``±'' and ``352. 2''), two were
ranges, one was an error in the old map and one was a wrong pair. The
re-measurement also showed that two old values belonged to a different
sample in a ``respectively'' sentence, and these are now flagged on the
map. The registered rule fixes paper, property and unit but does not
require conditions, mass basis or cell type to match, and it allows one
new row to serve several old ones; counted after the result, five new
rows were shared by ten old rows, and leaving those out gives 163 of 167
(97.6\%), which we report as a post-hoc description, not a revised
result.

\textbf{Supplementary Note 6 \textbar{} Specialist answers.} One
specialist (M.M., one of the authors) answered six questions on
capacitance, two of which converged on the same answer: values compared
across families should be three-electrode values normalised to
active-material mass; values above about 3,500 F g\textsuperscript{−1}
should be kept with a flag; a two-electrode device value written under
the electrode material's name is acceptable; capacitance after cycling
belongs in a retention column; and mass loading is what a reviewer would
check first. In an earlier set, the same specialist settled three rules
on which the two judges had split (for example, whether a residual
alumina phase from the precursor disqualifies a sample from the
pure-MXene column); the answers sided with Claude on one rule and with
GPT on two, so following either judge alone would have fixed at least
one rule wrongly.

\textbf{Supplementary Note 7 \textbar{} A reference database with
different recording rules.} In perovskite solar cells we did not reach
agreement with the Perovskite Database Project (v1.0.1, a human-curated
set of about 42,400 devices)\textsuperscript{39}, mainly because its
recording rules differed from ours, for example over which additive
counts as part of the composition. Comparing against a reference means
adopting its rules first, which is the lesson the specialist questions
also taught.

\subsection{Supplementary Figures and
Tables}\label{supplementary-figures-and-tables}

\textbf{Supplementary Figure 1 \textbar{} Planted rows classified
correctly by each judge in every property round (per-round view of Fig.
2).} Each column is one round (n = 62 rounds with per-kind control
results in the version of 2 November 2026, in chronological order); each
row is one judge on one kind of planted row: changed rows that should be
marked wrong (8 per round), blanked rows that should be marked missing
(4 per round, introduced after the first rounds) and intact copies that
should be supported (6 per round). Dark blue cells: every planted row of
that kind classified correctly; light blue cells: at least 75\%; red
cells: below 75\%; empty cells: kind not used in that round. Columns
outlined in dark red are rounds in which a judge missed a threshold;
these rounds received no score and released nothing. Misses inside
passing rounds (light cells) stayed within the round's threshold. With
eight rows per kind, catching all eight is compatible with a miss rate
of up to about 31\% (exact one-sided 95\% bound). Recent rounds also
contain one further kind of planted row (two per round, counted in Table
1) that is not shown here and is described to reviewers on request.

\includegraphics[width=1\linewidth,height=\textheight,keepaspectratio]{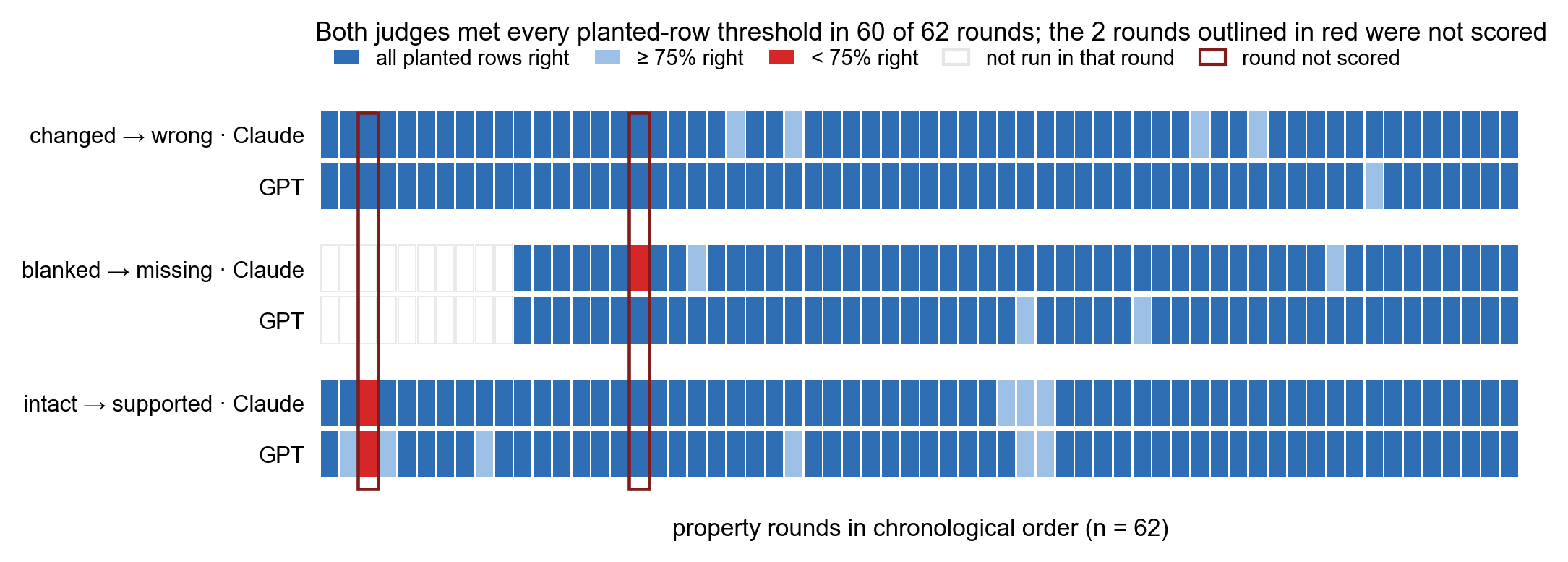}

\textbf{Supplementary Figure 2 \textbar{} Four failures and where each
sat in the pipeline.} Controls that were wrong (planted-row
construction), agreement that ignored a human inclusion rule (field
definition), recipes attached to the wrong sample (linking between rows)
and a number broken after judging (map building). For each, the check
that should have caught the error and the check that did catch it are
shown. None was caught by the check designed for it.

\includegraphics[width=1\linewidth,height=\textheight,keepaspectratio]{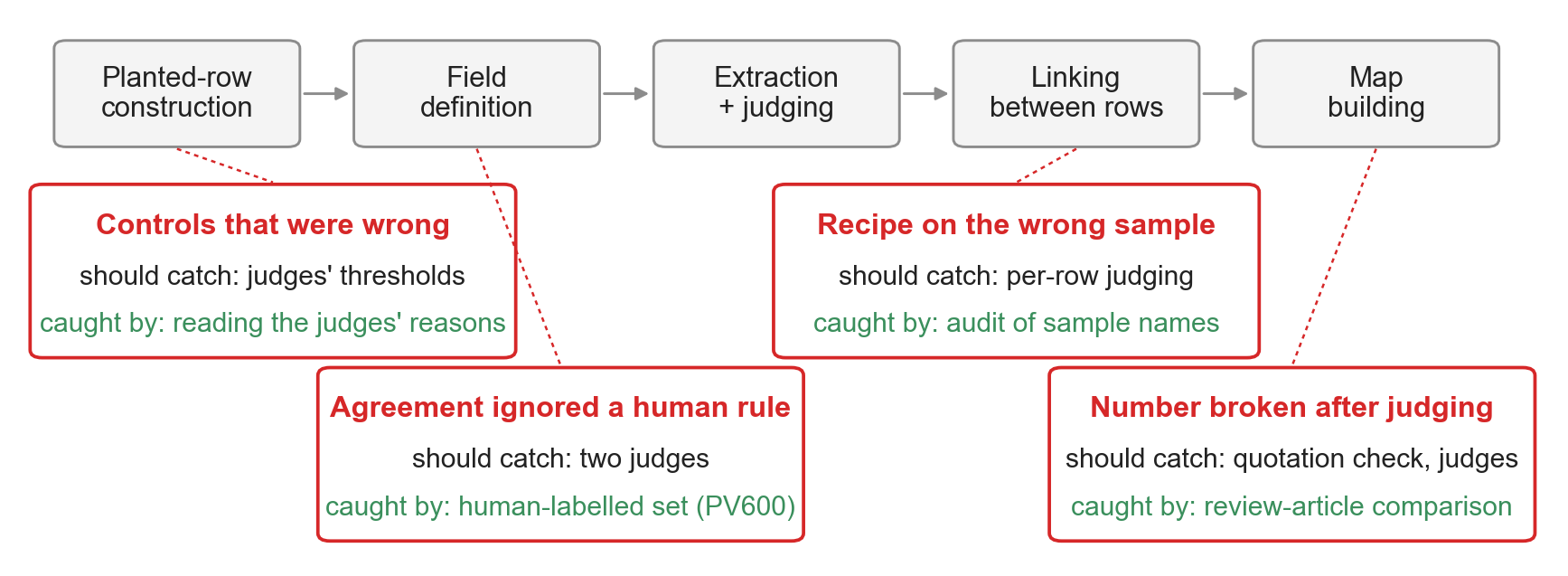}

\textbf{Supplementary Figure 3 \textbar{} Measuring an engine upgrade
with three pre-registered pairing rules.} Old specific-capacitance rows
(n = 340) from the map before re-measurement were paired with rows from
the re-measured round. Bars show paired old rows, ambiguous rows (more
than one candidate after tie-breaking) and old rows with no new
candidate; text gives agreement within pairs and the registered verdict.
Rules 1 and 2 paired by sample name and conditions (Rule 2 also by
electrolyte and cell type) and were undecidable because ambiguous rows
outnumbered pairs; Rule 3 paired rows from the same source sentence and
passed. Agreement means the same number from the same sentence, not the
same measurement context.

\includegraphics[width=1\linewidth,height=\textheight,keepaspectratio]{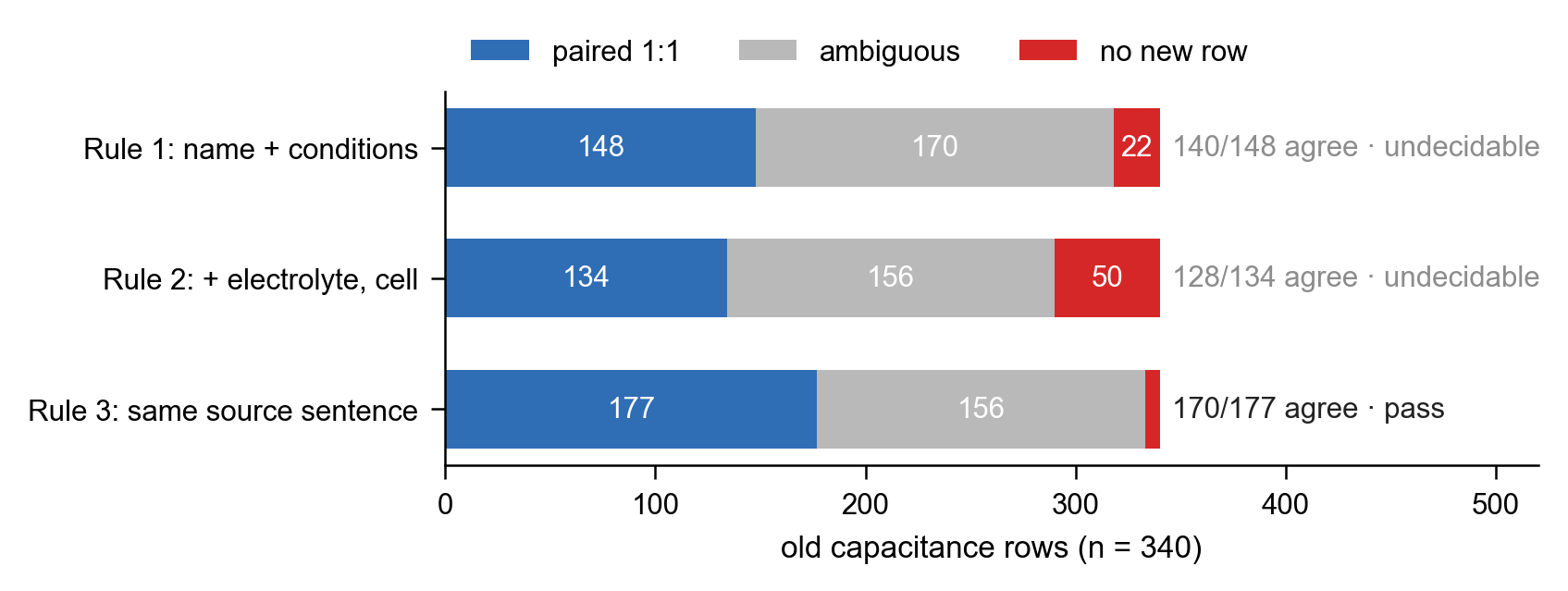}

\textbf{Supplementary Table 2 \textbar{} Released values by property and
family: values (papers).} MXene, not shown as a column: 6,032 values
from 1,002 papers in 34 property columns on the main map.

{\def\LTcaptype{none} 
\begin{longtable}[]{@{}
  >{\raggedright\arraybackslash}p{(\linewidth - 10\tabcolsep) * \real{0.3291}}
  >{\raggedleft\arraybackslash}p{(\linewidth - 10\tabcolsep) * \real{0.1266}}
  >{\raggedleft\arraybackslash}p{(\linewidth - 10\tabcolsep) * \real{0.1266}}
  >{\raggedleft\arraybackslash}p{(\linewidth - 10\tabcolsep) * \real{0.1646}}
  >{\raggedleft\arraybackslash}p{(\linewidth - 10\tabcolsep) * \real{0.1266}}
  >{\raggedleft\arraybackslash}p{(\linewidth - 10\tabcolsep) * \real{0.1266}}@{}}
\toprule\noalign{}
\begin{minipage}[b]{\linewidth}\raggedright
Property
\end{minipage} & \begin{minipage}[b]{\linewidth}\raggedleft
Graphene
\end{minipage} & \begin{minipage}[b]{\linewidth}\raggedleft
TMD
\end{minipage} & \begin{minipage}[b]{\linewidth}\raggedleft
Phosphorene
\end{minipage} & \begin{minipage}[b]{\linewidth}\raggedleft
MOF
\end{minipage} & \begin{minipage}[b]{\linewidth}\raggedleft
COF
\end{minipage} \\
\midrule\noalign{}
\endhead
\bottomrule\noalign{}
\endlastfoot
\textbf{\emph{Energy storage}} & & & & & \\
Specific capacitance (F g\textsuperscript{−1}) & 3,303 (478) & 84 (7) &
97 (19) & 654 (86) & 119 (25) \\
Volumetric capacitance (F cm\textsuperscript{−3}) & 213 (62) & 4 (1) &
59 (11) & -- & 12 (3) \\
Areal capacitance (mF cm\textsuperscript{−2}) & 859 (147) & 2 (1) & -- &
80 (16) & 27 (3) \\
Capacitance retention (\%) & 499 (319) & 7 (4) & -- & 191 (93) & 14
(7) \\
Battery capacity (mAh g\textsuperscript{−1}) & 3,651 (309) & 559 (38) &
104 (11) & 57 (7) & 295 (35) \\
Battery capacity retention (\%) & 367 (154) & 43 (20) & -- & -- & -- \\
\textbf{\emph{Catalysis}} & & & & & \\
HER overpotential & 237 (46) & 353 (61) & 33 (6) & 137 (31) & 33 (6) \\
OER overpotential & 266 (71) & 163 (40) & 25 (6) & 394 (88) & 38 (6) \\
Photocatalytic H\textsubscript{2} evolution & 99 (34) & 74 (27) & -- &
67 (18) & 268 (45) \\
\textbf{\emph{Surface and sorption}} & & & & & \\
BET surface area (m\textsuperscript{2} g\textsuperscript{−1}) & 150 (70)
& 88 (38) & -- & 1,076 (381) & 528 (208) \\
CO\textsubscript{2} uptake & 160 (30) & -- & -- & 333 (61) & 72 (15) \\
Desalination / membrane & 343 (45) & -- & -- & 97 (20) & -- \\
\textbf{\emph{Transport and electronic}} & & & & & \\
Electrical conductivity & 147 (38) & -- & -- & 143 (51) & -- \\
Proton conductivity & -- & -- & -- & 201 (49) & -- \\
Thermal conductivity (W m\textsuperscript{−1} K\textsuperscript{−1}) &
497 (135) & 56 (17) & -- & -- & -- \\
Band gap (eV) & 137 (46) & 90 (41) & 43 (17) & 177 (62) & 100 (31) \\
\textbf{\emph{Other}} & & & & & \\
EMI shielding (dB) & 409 (109) & -- & -- & -- & -- \\
Gas-sensor response & 411 (78) & 193 (33) & 36 (10) & 321 (45) & 123
(12) \\
Photothermal efficiency (\%) & 7 (5) & 43 (26) & 30 (18) & 55 (48) &
-- \\
Drug loading & 119 (50) & -- & -- & 509 (193) & -- \\
\textbf{Total values (properties)} & \textbf{11,874} (19) &
\textbf{1,759} (14) & \textbf{427} (8) & \textbf{4,492} (16) &
\textbf{1,629} (12) \\
\end{longtable}
}

--, no released value. HER, hydrogen evolution reaction; OER, oxygen
evolution reaction; EMI, electromagnetic interference; TMD,
transition-metal dichalcogenides (MoS\textsubscript{2} and others).
Units are those of the released column. Counts read from the map and
family pages built on 3 December 2026 (the family totals equal those
shown on the public family pages). Areal capacitance and retention
columns were opened on rows already supported by both judges for
gravimetric capacitance (battery retention: for battery capacity),
without new judging; a unit test and a re-read of ten batches of
released rows (at most one wrong row per batch) checked the new columns.
Map values are fewer than the rows supported by both judges in Table 1
because each map shows one unit (for example F g\textsuperscript{−1}
only), and exact duplicates, planted rows, rows found wrong in the
re-read and, for MOFs, materials derived from MOFs are removed.

\textbf{Supplementary Table 3 \textbar{} The main claims of this
article, their status and their evidence.} Confirmatory: judged against
thresholds committed to version control before the judges ran.
Registered (adaptive): committed before its run, but registered after an
earlier rule had failed. Exploratory: decided after seeing data or not
registered. Descriptive: a count without a test. Qualitative: cases read
against the source. No claim compares the protocol with a version
without planted controls, because no such condition was run on the same
rows. The comparison with a single judge or none re-reads rows that the
same rounds extracted (Results); its design was committed before the
sample was drawn, and its interval crosses the threshold set for naming
the effect.

{\def\LTcaptype{none} 
\begin{longtable}[]{@{}
  >{\raggedright\arraybackslash}p{(\linewidth - 6\tabcolsep) * \real{0.3800}}
  >{\raggedright\arraybackslash}p{(\linewidth - 6\tabcolsep) * \real{0.1600}}
  >{\raggedright\arraybackslash}p{(\linewidth - 6\tabcolsep) * \real{0.2800}}
  >{\raggedright\arraybackslash}p{(\linewidth - 6\tabcolsep) * \real{0.1800}}@{}}
\toprule\noalign{}
\begin{minipage}[b]{\linewidth}\raggedright
Claim
\end{minipage} & \begin{minipage}[b]{\linewidth}\raggedright
Status
\end{minipage} & \begin{minipage}[b]{\linewidth}\raggedright
Evidence
\end{minipage} & \begin{minipage}[b]{\linewidth}\raggedright
Where
\end{minipage} \\
\midrule\noalign{}
\endhead
\bottomrule\noalign{}
\endlastfoot
Each released row passed a quotation check and was supported by two
judges from different model families in a round whose planted rows met
thresholds committed beforehand (the areal-capacitance and retention
columns were opened on such rows without new judging; Supplementary
Table 2) & Confirmatory (per round); card-before-judging order confirmed
for 119 of 125 property rounds, 6 not checkable; recipe and linking
rounds not checked this way & round cards and score files in version
control & Results; Methods (Judges and release rule;
Pre-registration) \\
104 of 125 property rounds with a score file passed, 9 failed, 5 were
undecidable, 7 have no recorded verdict; 11 of 13 recipe and linking
rounds passed, 2 were declared invalid & Descriptive & round ledger &
Results; Supplementary Table 1 \\
The loop released 6,032 MXene values from 1,002 papers and 20,181 values
in five other families & Descriptive & maps built on 3 December 2026 &
Results; Supplementary Table 2 \\
Post-release re-reads found 13 wrong rows in 200 MOF and COF
surface-area rows (6.5\%; Wilson 95\% 3.8--10.8\%) & Descriptive & 20
random released rows per round, fixed seed, read by the pipeline agent
(same family as one judge; not independent, not human) & Results;
Supplementary Note 2 \\
The map contained 233 of 265 MXene capacitance values found by two model
readers in 40 random papers (87.9\%) & Exploratory (biased upwards) &
two model readers; values both missed are not counted & Results \\
Two judges missed the same 7 of 12 planted condition-only errors &
Descriptive & one planted test & Supplementary Note 2 \\
Rows flagged by only one judge split 83 (Claude) to 96 (GPT) in three
GPT-extracted rounds & Descriptive (no test) & B3, M8, G4 &
Supplementary Note 2 \\
Judges supported 42 of 45 values that human annotators had excluded
(PV600) & Descriptive & one human-labelled set & Results \\
1,767 of 3,962 recipe-linked values carried another sample's name; after
linking became a judged step, displayed mismatches fell from 913 to 103
& Descriptive & audit of the map version at the time; four passing
linking rounds & Results; Supplementary Note 4 \\
A flattened superscript passed the quotation check, both judges and the
re-read & Qualitative & comparison with values quoted in review articles
& Results \\
The third pairing rule paired 177 of 340 old capacitance rows, 170
agreeing in value (identical or within 1\%) & Registered (adaptive) &
three rules, each committed before its run, each after the previous had
failed & Results; Supplementary Fig. 3 \\
163 of 167 after leaving out new rows shared by several old rows &
Exploratory (counted after the result) & same pairing output &
Supplementary Note 5 \\
Among pure electrodes in alkaline electrolyte, the MOF median was 2.8
times the graphene median & Descriptive under a pre-registered minimum
of ten papers per side; no interval; not adjusted for mass loading &
Fig. 5 & Results \\
The drug-carrier round passed the same thresholds; for 123 of 124
encapsulation efficiencies in a human-curated PLGA table the engine
released a value within 2\% from the same paper (formulations not
paired) & Confirmatory (round pass) / Descriptive (table match, 13 of 59
papers) & 300 open-access papers; corrected comparison script, both
results kept & Results; Supplementary Note 3 \\
The public map's sampled error rate was 7.1\% (4.2--10.2\%) under the
reader rule fixed in the design, 11.3\% by GPT alone and 12.2\% when
either reader objects; every sampled number was in its source &
Descriptive (sample and reader rule committed before reading; AI readers
only) & 300 random map values per measurement, two measurements &
Results; Methods \\
On the same extracted rows, both judges released 6.7\% wrong rows
against 8.9\% for the quotation check alone (difference 2.2 points,
1.5--2.8) & Design committed before sampling; interval crosses the
threshold set for naming the effect; AI readers only, who disagreed on
53 of 240 rows & 240 rows, 60 per judge-verdict group, two blind readers
& Results; Methods \\
Specialist answers became rules for later rounds & Qualitative (one
co-author; not external validation) & six rule questions & Results;
Supplementary Note 6 \\
\end{longtable}
}

Round thresholds are point thresholds on small planted sets (8, 4 and 6
rows per kind, and from 29 October at most 2 wrong rows among 20
re-read); see Discussion.

\end{document}